\documentclass{article}

\usepackage[table,dvipsnames]{xcolor}
\usepackage{iclr2027_conference,times}

\usepackage{amsmath,amsfonts,bm}

\def\eqref#1{equation~\ref{#1}}

\def\1{\bm{1}}

\DeclareMathAlphabet{\mathsfit}{\encodingdefault}{\sfdefault}{m}{sl}
\SetMathAlphabet{\mathsfit}{bold}{\encodingdefault}{\sfdefault}{bx}{n}

\usepackage{hyperref}
\usepackage{url}
\usepackage{graphicx}
\usepackage{algorithm}
\usepackage{algorithmic}
\usepackage{amssymb}
\usepackage{amsmath}
\usepackage{multirow}
\usepackage{booktabs}
\usepackage{colortbl}
\usepackage{tabularx}
\usepackage{placeins}

\definecolor{oursbg}{HTML}{F2F5F9}
\definecolor{bestred}{HTML}{C00000}
\definecolor{secondblue}{HTML}{0055D4}
\definecolor{promptink}{HTML}{4B6691}

\title{ARDrive: Adaptive Retrieval-Augmented Generation for Autonomous Driving}

\author{
    Xiaohan Zhang$^{1,*}$,
    Qihao Peng$^{2,*}$,
    Lun Luo$^{1,\dagger}$,
    Wangping Xu$^{3}$,
    Mingxia Chen$^{2}$,\\
    Maochun Luo$^{2}$,
    Lizhe Liu$^{2}$,
    Si-Yuan Cao$^{1}$,
    Hui-liang Shen$^{1}$,
    Sheng Yang$^{2}$\\[6pt]
    {\small $^{1}$College of Information Science and Electronic Engineering, Zhejiang University, Hangzhou 310027, China}\\
    {\small $^{2}$Cainiao, Alibaba Group}\\
    {\small $^{3}$Polytechnic Institute, Zhejiang University, Hangzhou 310015, China}\\[4pt]
    {\small \texttt{zhangxh2023@zju.edu.cn}}\\[4pt]
    {\small $^{*}$Equal contribution \quad
    $^{\dagger}$Corresponding author}
}

\iclrfinalcopy

\begin{document}

\maketitle

\fancyhead[L]{Preprint}

\begin{abstract}
Retrieval-augmented generation (RAG) has recently been introduced to enhance the reasoning ability of vision-language models (VLMs) for autonomous driving (AD) by incorporating external driving knowledge. However, existing RAG-based AD systems typically perform retrieval indiscriminately, assuming that external knowledge is always beneficial. This assumption does not always hold. RAG can be redundant in simple scenarios and may even introduce misleading information when retrieval is imperfect, leading to extra latency and hallucinated reasoning. To address this limitation, we propose ARDrive, a RAG-aware driving framework that formulates retrieval usage as a learnable, context-dependent decision rather than a fixed inference procedure. ARDrive introduces a learnable \texttt{[RAG]} token as a dynamic retrieval gate and trains it through a two-stage RAG-aware pipeline. First, supervised fine-tuning (SFT) establishes initial retrieval awareness using performance-gain-driven pseudo labels generated by comparing RAG and No-RAG reasoning outcomes with an LLM-based semantic scorer. Second, RAG-aware reinforcement learning (RL) further refines the retrieval policy by directly optimizing the trade-off between reasoning accuracy and retrieval cost. Experiments on public AD benchmarks show that ARDrive reduces reasoning latency by 14\% and RAG activation by 34\%, while improving driving reasoning performance over conventional always-RAG baselines.
\end{abstract}

\section{Introduction}
\label{sec:intro}

Recent progress in autonomous driving has shifted attention from perception-centric frameworks~\citep{TransFuser, UniAD, LOCC, CGFormer} toward reasoning-oriented agents~\citep{DriveGPT4, DriveLM} that interpret complex scenes and make context-aware decisions. With the emergence of large vision-language models~\citep{video-llava, internvl, SigLIP}, driving agents are increasingly equipped with multimodal reasoning capabilities that connect visual perception with linguistic understanding. Despite these advances, their reasoning ability remains constrained by the knowledge acquired during training, resulting in limited generalization when encountering previously unseen driving situations~\citep{q11}. 

To address this problem, recent AD studies~\citep{safeauto, RAG-Driver, RealDrive} have adopted retrieval-augmented generation (RAG)~\citep{RAG} to incorporate external knowledge into model reasoning. For each driving scenario, these methods retrieve relevant external information (\emph{e.g.}, expert demonstrations, previous experiences, or scene priors) based on the current observation and integrate the retrieved content into the reasoning process to enhance generation.

\begin{figure}[!htb]
  \centering
  \includegraphics[width=0.5\linewidth]{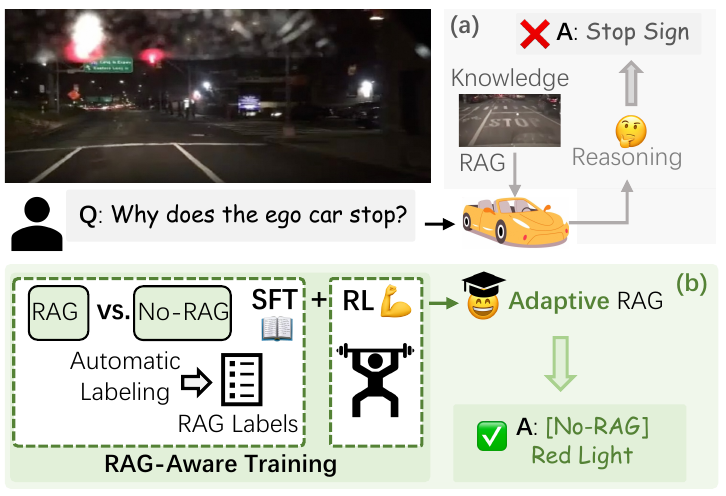}
   \caption{
    Illustration of our motivation and framework.
    (a) In autonomous driving, existing RAG-based frameworks perform retrieval at every reasoning step. However, RAG is not always necessary. Unnecessary RAG results in excessive computational overhead and may even mislead the reasoning process.
    (b) ARDrive learns an adaptive RAG policy through RAG-aware training and dynamically decides when RAG is necessary, achieving a better accuracy-efficiency trade-off.
    }

   \label{fig:head}
   \vspace{-0.2cm}
\end{figure}

Despite their promising results, existing RAG-based driving frameworks typically retrieve external knowledge at every reasoning step~\citep{safeauto, RAG-Driver}. This always-RAG paradigm introduces two limitations. First, retrieval can be redundant in simple driving scenarios where the visual observation and ego-state information are already sufficient for decision making~\citep{adaptiverag, DriveAgentR1}, leading to unnecessary computational overhead and inference latency. Second, retrieved knowledge is not guaranteed to be reliable, since imperfect retrieval engines or databases may return irrelevant or misleading experiences~\citep{safeauto, RAG-Driver}, which can further induce hallucinated reasoning. As shown in Fig.~\ref{fig:head}(a), an example from the BDD-X dataset~\citep{BDDX} illustrates that reasoning without RAG in this case not only improves efficiency but also reduces hallucinations introduced by imperfect external knowledge.

To overcome these limitations, we propose ARDrive, a RAG-aware vision-language framework for autonomous driving that learns to decide when retrieval is necessary (Fig.~\ref{fig:head}(b)). Instead of treating RAG as a fixed inference operation, ARDrive formulates retrieval usage as a context-dependent decision conditioned on the current driving scene, ego-state, and task prompt. Specifically, ARDrive introduces a learnable \texttt{[RAG]} token as a dynamic retrieval gate, allowing the model to jointly predict the driving response and whether external knowledge should be invoked. Learning such a retrieval policy is non-trivial because existing AD benchmarks do not provide annotations indicating whether RAG should be used. Moreover, unlike adaptive retrieval in text-only tasks~\citep{selfrag, DRAGIN, KETOD}, retrieval necessity in multimodal driving cannot be determined solely from the input text. It depends on whether retrieved knowledge actually improves the final reasoning outcome. To address this challenge, we design a two-stage RAG-aware training strategy. In the SFT stage, we construct retrieval supervision through a performance-gain-driven automatic labeling mechanism, where RAG and No-RAG outputs are compared against the ground truth using an LLM-based semantic scorer (Qwen-Max~\citep{qwen}). In the RL stage, we further refine the retrieval policy with an explicit retrieval cost, directly optimizing the trade-off between reasoning performance and inference efficiency. Overall, ARDrive provides a principled learning framework for adaptive RAG in autonomous driving.

We summarize our main contributions as follows:
\begin{itemize}
    \item We make the first attempt to study adaptive retrieval-augmented generation (RAG) for autonomous driving (AD). Different from existing always-RAG frameworks, ARDrive formulates retrieval usage as a learnable, context-dependent decision and enables driving agents to determine when external knowledge is necessary.
    
    \item We develop a driving-specific two-stage training framework for adaptive retrieval. SFT initializes the retrieval policy through joint supervision of retrieval decisions and ground-truth driving responses, while RL enables the model to actively explore and execute retrieval strategies, optimizing downstream task rewards with explicit retrieval costs. Together, these components enable the framework to achieve effective adaptive RAG for AD.
    
    \item Extensive experiments on public benchmarks (BDD-X~\citep{BDDX} and DriveLM~\citep{DriveLM}) show that ARDrive reduces reasoning latency by 14\% and RAG usage by 34\%, while improving driving reasoning performance over conventional always-RAG baselines, achieving a better accuracy-efficiency trade-off. Further evaluation on Bench2Drive demonstrates the benefits of adaptive retrieval in closed-loop driving.
\end{itemize}

\section{Related Work}
\label{sec:Related_Work}

\textbf{VLMs in Autonomous Driving.}  
The integration of vision-language models (VLMs) into autonomous driving (AD) has enabled interpretable and reasoning-driven decision making. Early end-to-end architectures such as TransFuser~\citep{TransFuser} and UniAD~\citep{UniAD} focused on sensor fusion and control prediction without explicit reasoning. With the emergence of large VLMs~\citep{video-llava, internvl, SigLIP}, models such as DriveVLM~\citep{DriveVLM} and DriveLM~\citep{DriveLM} introduced language-based reasoning for scene understanding, prediction, and planning. DriveGPT4~\citep{DriveGPT4} further produced interpretable driving rationales, while DriveAgent-R1~\citep{DriveAgentR1} dynamically switched between textual and visual reasoning based on scene complexity. However, most VLM-based systems still rely primarily on internal knowledge, which limits their generalization to unseen scenarios. This motivates the use of external knowledge through retrieval-augmented generation (RAG). 

\textbf{Retrieval-Augmented Generation in Autonomous Driving.}  
RAG~\citep{selfrag, adaptiverag, DRAGIN} enhances language models by retrieving external knowledge for context-aware reasoning, and has recently been extended to autonomous driving to improve interpretability and generalization. For example, RAG-Driver~\citep{RAG-Driver} aligns visual observations and control signals through in-context retrieval, while RAC3~\citep{RAC3} retrieves similar corner cases to mitigate hallucinations. SafeAuto~\citep{safeauto} employs safety-oriented memory retrieval for relevant driving priors. Despite these advances, existing RAG-based AD frameworks mainly focus on what knowledge to retrieve, while treating retrieval itself as a fixed operation at every reasoning step. Such an always-RAG design can be redundant in simple scenarios and may even degrade reasoning when the retrieved knowledge is irrelevant. These limitations motivate adaptive RAG mechanisms that allow driving agents to decide when retrieval is truly required.

\textbf{Adaptive Retrieval-Augmented Generation}
Recent studies~\cite{adaptiverag, selfrag, SKR, Repoformer} have explored adaptive retrieval to avoid unnecessary retrieval. SKR~\citep{SKR} leverages LLMs' self-knowledge to determine when external information is needed, while Repoformer~\citep{Repoformer} learns a self-supervised retrieval policy to assess whether retrieved contexts improve code generation. Unlike prior approaches that solely rely on self-supervised signals, ARDrive further optimizes the policy via reinforcement learning using downstream task rewards and retrieval costs. This advances AD-RAG beyond always-on retrieval toward task-aware knowledge augmentation, enabling AD systems to selectively exploit driving experiences according to their actual task utility while balancing performance and efficiency.

\section{Method}
\label{sec:Method}

\subsection{Problem Formulation and Framework}
\label{sec:Problem_Formulation_and_Framework_Overview}

In the vision-language reasoning task for autonomous driving, each driving sequence is represented as a set of multimodal observations defined as  
\begin{equation}
    \mathcal{D} = \{(V_t, s_t, p_t, y_t)\}_{t=1}^T,
\end{equation}
where $V_t$ denotes the visual observations such as multi-view images or videos at time $t$, $s_t$ represents sensor and vehicle state information including speed, curvature, and acceleration, $p_t$ is a language instruction, and $y_t$ is the corresponding reasoning output.

Existing RAG-based driving frameworks~\citep{safeauto, RAG-Driver, RealDrive, RAC3, RALAD} assume that at each reasoning step $t$, the model retrieves a set of external memory items $\mathcal{M}_t = \{m_i\}_{i=1}^k$, such as relevant driving scenes or expert demonstrations, to enhance response generation:
\begin{equation}
    y_t = f_\theta(V_t, s_t, p_t, \mathcal{M}_t),
\end{equation}
where $f_\theta$ denotes the reasoning function. Although this always-RAG formulation has shown promising results~\citep{RAG-Driver, safeauto}, it relies on a fixed retrieval assumption that external memory should always be invoked. This assumption increases inference cost and may even mislead the model when the retrieved knowledge is irrelevant or imperfect~\citep{selfrag}.

\begin{figure}[!htb]
  \centering
  \includegraphics[width=0.6\linewidth]{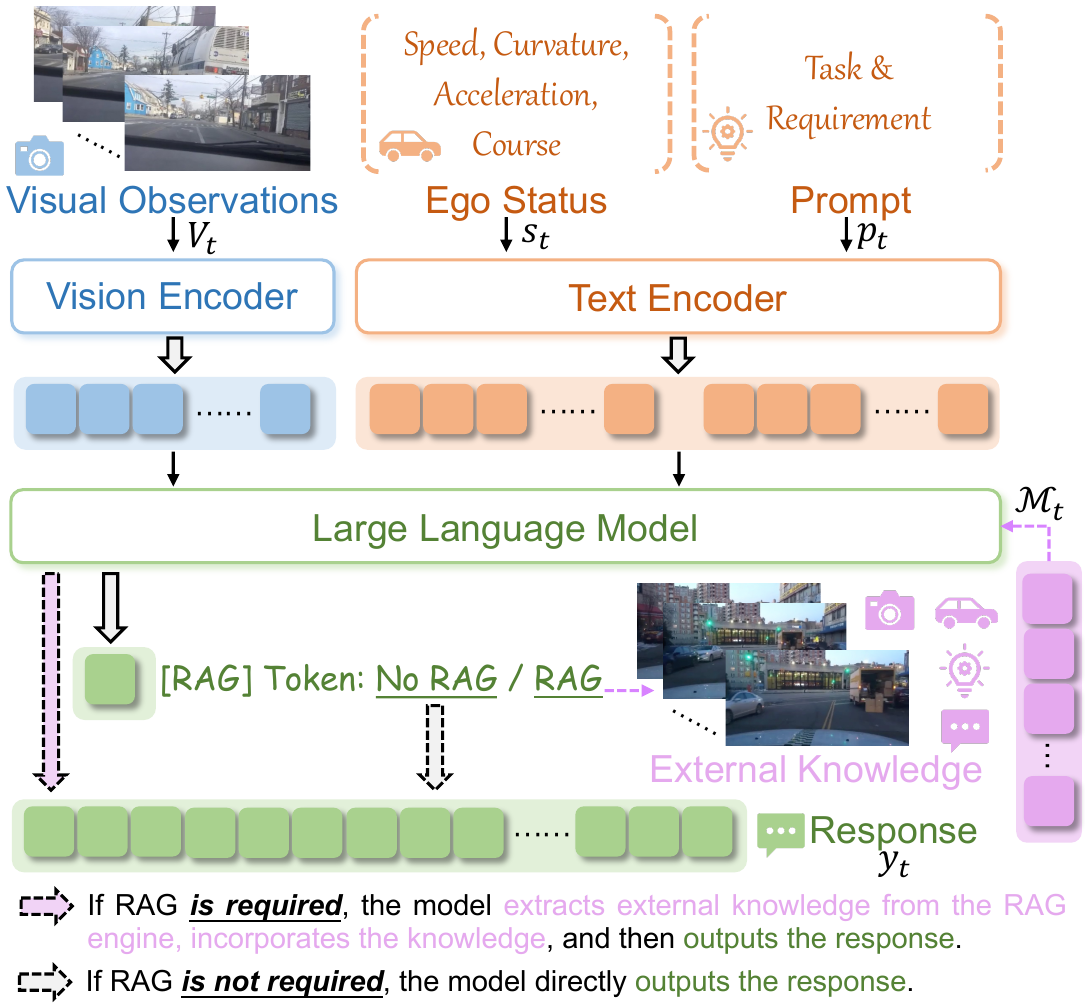}
   \caption{
    Overall framework of ARDrive. 
    Given multimodal inputs (\emph{e.g.}, visual observations, ego-vehicle status, and textual task prompts), ARDrive first encodes them through a vision and a text encoder. 
    A \texttt{[RAG]} token is injected into the large language model to determine whether retrieval should be performed. If RAG is required, the model queries external knowledge and incorporates it into the generation context. Otherwise, the model directly produces the driving reasoning and response.}
   \label{fig:overall}
   \vspace{-0.2cm}
\end{figure}

In contrast, ARDrive treats retrieval usage as a context-dependent decision conditioned on the current multimodal driving state, as illustrated in Fig.~\ref{fig:overall}. Formally, we introduce a binary RAG decision variable $r_t \in \{0,1\}$, where $r_t = 1$ indicates that RAG should be performed at step $t$ and $r_t = 0$ otherwise. The reasoning process is defined as
\begin{equation}
    y_t =
    \begin{cases}
        f_\theta(V_t, s_t, p_t, \mathcal{M}_t), & \text{if } r_t = 1, \\
        f_\theta(V_t, s_t, p_t), & \text{if } r_t = 0.
    \end{cases}
\end{equation}

The objective is to learn an adaptive RAG policy $\pi_\phi(r_t \mid V_t, s_t, p_t)$ that maximizes reasoning quality while minimizing unnecessary retrieval cost. In other words, the policy should trigger RAG only when the expected benefit of external knowledge outweighs its inference cost. This formulation differs from previous RAG-based driving systems~\citep{safeauto, RAG-Driver, RealDrive, RAC3, RALAD}, which treat RAG as a fixed operation at every reasoning step.

We realize the adaptive RAG strategy through a learnable \texttt{[RAG]} token. This token serves as a dynamic retrieval gate that predicts whether external knowledge should be invoked for the current context. When the \texttt{[RAG]} token indicates that retrieval is necessary, the model queries an RAG engine~\citep{safeauto} to obtain relevant external knowledge and uses it for response generation. Otherwise, the model proceeds with in-context reasoning directly. The central challenge is therefore how to train this token to capture the actual utility of retrieval, rather than merely imitating a fixed retrieval pattern.

\subsection{RAG-Aware Training Strategy}
\label{sec:Trianing}
To train the RAG-aware ability of the \texttt{[RAG]} token, we adopt a two-stage RAG-aware training strategy composed of a supervised fine-tuning (SFT) stage and a reinforcement learning (RL) stage. The SFT stage aims to establish initial RAG awareness by providing the model with supervision signals that indicate when RAG should be performed, enabling the learnable \texttt{[RAG]} token to acquire a preliminary decision capability. However, the SFT objective is constrained by sample-level supervision and imperfect labels, which limits the model's ability to fully develop accurate RAG decision-making \citep{Stiennon2020Summarize, instructGPT}. To overcome this limitation, the subsequent RL stage refines the RAG policy and further unlocks the potential of the model \citep{DriveAgentR1} by directly optimizing the balance between reasoning efficiency and accuracy.

\subsubsection{RAG-Aware Supervised Fine-Tuning (SFT)}
\label{sec:SFT}

\begin{figure}[!htb]
  \centering
  \includegraphics[width=1.0\linewidth]{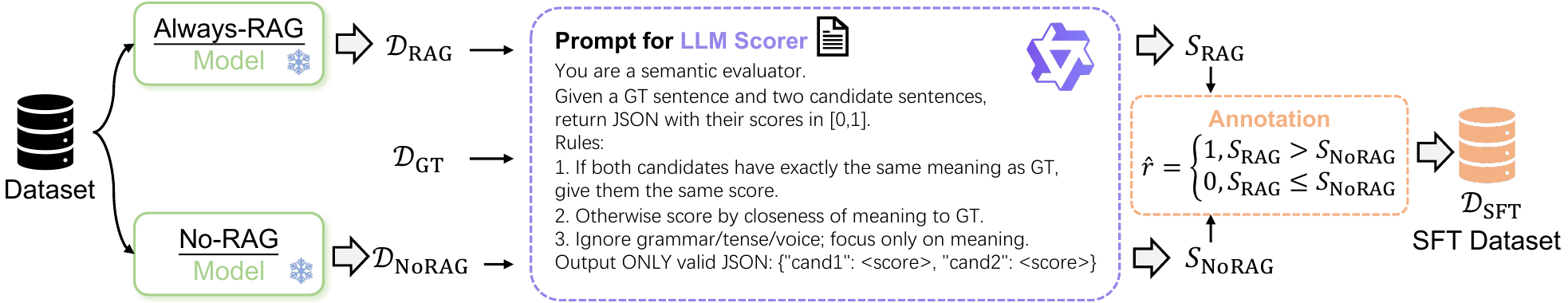}
   \caption{Pipeline of our automatic labeling mechanism for SFT data construction, for example on driving explanation tasks \citep{BDDX}. We first run an Always-RAG model and a No-RAG model on the same dataset to obtain two sets of reasoning outputs ($\mathcal{D}_{\text{RAG}}$ and $\mathcal{D}_{\text{NoRAG}}$). A LLM-based semantic scorer (Qwen-Max \citep{qwen}) then compares each output with the ground-truth reasoning ($\mathcal{D}_{\text{GT}}$) and assigns normalized scores $S_{\text{RAG}}$ and $S_{\text{NoRAG}}$. Samples for which the RAG-enhanced output achieves a higher score are labeled as requiring RAG ($\hat{r}=1$), while others are labeled as not requiring RAG ($\hat{r}=0$). The resulting labeled set $\mathcal{D}_{\text{SFT}}$ is used for SFT.}
   \vspace{-0.2cm}
   \label{fig:SFT_data_pipeline}
\end{figure}

\begin{figure}[!htb]
  \centering
  \includegraphics[width=0.6\linewidth]{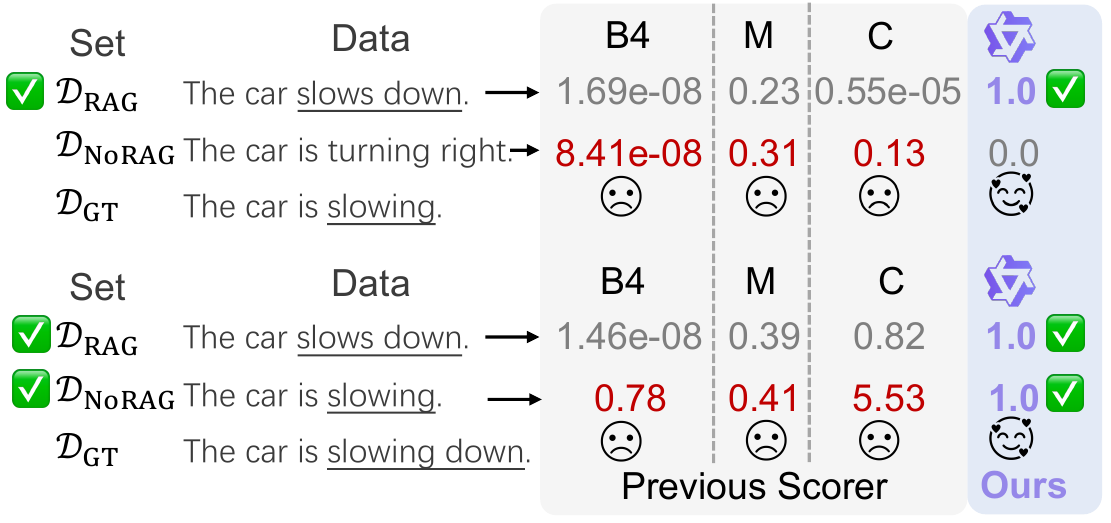}
   \caption{
    Comparison between traditional n-gram metrics (BLEU (B4), METEOR (M), CIDEr (C)) used in previous works \citep{RAG-Driver, safeauto} and our LLM-based semantic scorer (Qwen-Max \citep{qwen}). In certain cases, our scorer can more accurately identify semantically correct outputs and assign consistent scores to semantically equivalent sentences.}

   \label{fig:compare_scorer}
   \vspace{-0.2cm}
\end{figure}

The supervised fine-tuning (SFT) stage provides a cold start and equips the model with a fundamental understanding of the output format and basic RAG awareness \citep{DriveAgentR1, AdaThinkDrive}, ensuring that subsequent RL explores within a meaningful policy space rather than performing random actions~\citep{DPO, CPPO}. Therefore, we introduce an SFT stage to stabilize the training process and initialize the RAG decision behavior.

\textbf{Data Preparation.} Current autonomous driving benchmarks~\citep{BDDX, DriveLM} lack annotations that indicate when RAG is needed, making direct supervision infeasible. Unlike natural language processing tasks~\citep{selfrag, DRAGIN, KETOD} that can determine the inference mode based on textual analysis, the necessity of RAG in multimodal driving data depends on the potential performance gain obtained from RAG, which cannot be intuitively inferred from the contextual information in the data. This motivates us to develop a labeling mechanism that automatically generates supervision signals by comparing the outputs of No-RAG and Always-RAG models with the ground-truth reasoning.

As illustrated in Fig.~\ref{fig:SFT_data_pipeline}, we first run two pretrained models on the original driving dataset, including an Always-RAG model that performs RAG at every reasoning step and a No-RAG model that relies solely on in-context information. These two models share the same baseline (Video-LLaVA-7B \citep{video-llava}) and differ only in whether RAG is enabled, so any performance gap can be attributed solely to the use of RAG.
For each sample, both models generate reasoning results to construct two output sets, denoted as $\mathcal{D}_{\text{RAG}}$ and $\mathcal{D}_{\text{NoRAG}}$, respectively. By measuring which output aligns better to the ground-truth reasoning, we can determine whether RAG is necessary for the current sample. Therefore, a reliable evaluator is required to quantify the performance gap between the model outputs and the ground-truth reasoning. For language-based driving explanation tasks \citep{BDDX}, previous approaches \citep{RAG-Driver,safeauto} typically rely on n-gram based metrics (\emph{e.g.}, BLEU~\citep{BLEU4}, METEOR~\citep{METEPE}, and CIDEr~\citep{CIDEr}). While these metrics work reasonably well on average~\citep{RAG-Driver,safeauto}, we observe that in certain cases they may fail to capture semantic correctness, as illustrated by examples in Fig.~\ref{fig:compare_scorer}. To reduce such evaluation noise and obtain more reliable supervision, we employ an LLM-based semantic scorer (Qwen-Max~\citep{qwen}) motivated by recent achievements of large language models (LLMs) in semantic comprehension~\citep{LLaMA, qwen, selfrag} to provide semantically faithful scoring, as shown in Fig.~\ref{fig:SFT_data_pipeline} and Fig.~\ref{fig:compare_scorer}. 

We then use the proposed scorer to compute normalized scores $S_{\text{RAG}}$ and $S_{\text{NoRAG}}$ in $[0,1]$ for each pair of outputs, measuring their semantic alignment with the ground-truth set $\mathcal{D}_{\text{GT}}$. The RAG label $\hat{r}$ is assigned as
\begin{equation}
    \hat{r} =
    \begin{cases}
        1, & \text{if } S_{\text{RAG}} > S_{\text{NoRAG}}, \\
        0, & \text{otherwise.}
    \end{cases}
\end{equation}

This means that a sample is labeled as requiring RAG only when the RAG-enhanced output receives a higher score than the No-RAG output. The labeling scheme is consistent with our focus on the accuracy–efficiency trade-off, since a sample is considered to require RAG only when RAG brings a performance gain over the No-RAG output. In addition, for numerical outputs, we directly compare the mean squared error (MSE). Finally, we produce a pseudo-labeled dataset $\mathcal{D}_{\text{SFT}}$, which serves as the supervision for fine-tuning the \texttt{[RAG]} token introduced in Sec.~\ref{sec:Problem_Formulation_and_Framework_Overview}.

\textbf{Annotation Check.}
We manually inspect a random subset of annotations. Since the labels are generated automatically by comparing RAG and No-RAG outputs, they can be noisy due to scene ambiguity and biases in the pretrained models. In practice, we review triplets of \{ground truth, RAG output, No-RAG output\} and verify that the assigned scores are reasonable (\emph{e.g.}, the output that is closer to the ground truth receives the higher score). A quantitative audit on the subset shows that the automatically assigned labels agree with majority human judgment in 99\% of action samples and 92\% of justification samples.
This confirms that most labels align with human judgment and increases the reliability of the supervision signal used to train the \texttt{[RAG]} token in the SFT stage.

Finally, the resulting dataset $\mathcal{D}_{\text{SFT}}$ is used to supervise the training of ARDrive. During this stage, the learnable \texttt{[RAG]} token is optimized to predict whether RAG should be activated, while the remaining tokens are trained to generate coherent reasoning conditioned on the selected RAG mode.

\subsubsection{RAG-Aware Reinforcement Learning (RL)}
\label{sec:RL}

While SFT allows the model to imitate RAG behaviors from offline data, it is fundamentally constrained by the quality of its supervision~\citep{Stiennon2020Summarize}. Since the necessity of RAG is inferred from automatically generated pseudo labels, some label noise is unavoidable. This limits the accuracy ceiling of the learned RAG decisions and prevents SFT from fully capturing the optimal RAG policy. Therefore, we introduce an RAG-aware RL stage that refines the decision policy using outcome-based feedback and directly optimizes the balance between reasoning efficiency and accuracy~\citep{instructGPT}.


\textbf{RAG-Aware GRPO.} The core of our RAG-aware GRPO is to endow the \texttt{[RAG]} token with the ability to determine when RAG is necessary. Given a multimodal driving input $x_t = (V_t, s_t, p_t)$, we begin by sampling a set of $n$ candidate outputs $G_t = \{o_t^{(i)}\}_{i=1}^n$ from the old policy $\pi_{\text{old}}$. The current policy $\pi_{\phi}$ is then optimized using the reward signals associated with these candidates. For each output $o_t^{(i)}$, we compute a reward $R_t^{(i)}$ by comparing its prediction $y_t^{(i)}$ against the ground-truth reasoning $y_t^{\mathrm{GT}}$. For semantic tasks (driving explanation \citep{BDDX}), our LLM-based scorer (Sec.~\ref{sec:SFT}) produces a quality score $S_t^{(i)} \in [0,1]$. For numeric outputs, we convert the prediction error (\emph{e.g.}, MSE) into a bounded score using an exponential kernel, which controls the sensitivity to numeric deviations. Therefore, the reward definition becomes
\begin{equation}
R_t^{(i)} =
\begin{cases}
S_t^{(i)} - c_k r_t^{(i)}, 
& \text{Semantic} \\[4pt]
\exp\!\big(-\mathrm{MSE}(y_t^{(i)}, y_t^{\mathrm{GT}})\big) - c_k r_t^{(i)},
& \text{Numeric},
\end{cases}
\label{eq:reward_def}
\end{equation}
where $r_t^{(i)}$ is an indicator of whether RAG is triggered in the $i$-th candidate and $c_k$ is a scalar cost coefficient. With this design, RAG is encouraged only when its performance gain is large enough to outweigh the RAG cost, which encodes the desired accuracy–efficiency trade-off.

We then convert the per-candidate rewards into group-relative advantages $A_t^{(i)}$. For each candidate $o_t^{(i)}$, both the current policy $\pi_\phi$ and the old policy $\pi_{\mathrm{old}}$ evaluate its log-probability, and the PPO importance ratio~\citep{PPO} is computed as
\begin{equation}
\rho_t^{(i)} = \frac{\pi_\phi(o_t^{(i)} \mid x_t)}{\pi_{\mathrm{old}}(o_t^{(i)} \mid x_t)},
\end{equation}

We adopt the clipped objective used in GRPO \citep{GRPO}, where the ratio is truncated as
\begin{equation}
\tilde{\rho}_t^{(i)}
=
\mathrm{clip}\big(\rho_t^{(i)},\,1-\epsilon,\,1+\epsilon\big),
\label{eq:rho_clip}
\end{equation}
and the final optimization objective is
\begin{equation}
\mathcal{J}
=
-\mathbb{E}_t\!\left[
  \frac{1}{n}\sum_{i=1}^n
  \min\big(
      \rho_t^{(i)} A_t^{(i)},\,
      \tilde{\rho}_t^{(i)} A_t^{(i)}
  \big)
\right],
\label{eq:grpo_obj}
\end{equation}
\begin{equation}
\mathcal{L}_{\mathrm{RL}}
=
\mathcal{J}
+
\lambda\,\mathrm{KL}\!\left(
  \pi_\phi(\cdot\mid x_t)\,\|\,\pi_{\mathrm{ref}}(\cdot\mid x_t)
\right),
\label{eq:grpo_loss}
\end{equation}
where $\lambda$ controls the strength of KL regularization, constraining the updated policy from deviating excessively from the frozen reference policy $\pi_{\mathrm{ref}}$~\citep{GRPO}. 

\textbf{How the RAG-aware GRPO works.} Our RAG-aware GRPO refines the SFT prior by directly optimizing RAG decisions based on outcome-level rewards. By generating multiple candidate outputs under the same input state and normalizing their rewards within a group, GRPO~\citep{GRPO} highlights the relative utility of different RAG behaviors for each context, taking into account both performance gains and RAG cost. The policy is then updated to increase the likelihood of candidates whose RAG decisions achieve higher rewards, reflecting a better accuracy–efficiency trade-off. Through this mechanism, the \texttt{[RAG]} token gradually learns a context-dependent RAG policy that corrects SFT noise and aligns RAG behavior with actual task performance.

\section{Experiment}
\label{sec:Experiment}

\subsection{Dataset}
\label{sec:Dataset}
\textbf{BDD-X}~\citep{BDDX} is an explainable autonomous driving benchmark containing 77 hours of driving videos collected under diverse road and weather conditions. We use the processed version from RAG-Driver~\citep{RAG-Driver}, which takes an input video and control signals from the previous seven frames to perform three tasks, \emph{i.e.}, action prediction, justification generation, and next-frame speed/course prediction. The dataset contains 16,390 training and 2,123 test conversations, following the preprocessing protocol of prior work~\citep{RAG-Driver, safeauto}.

\textbf{DriveLM}~\citep{DriveLM}, built on nuScenes~\citep{nuScences}, uses six current-frame multi-view images and control signals, including trajectories from the previous three seconds, as input. We adopt the SafeAuto~\citep{safeauto} split with 3,447 training and 685 test conversations. Since test annotations for high-level reasoning are unavailable, we evaluate on the low-level motion prediction task~\citep{ADAPT, DriveLM, UniAD}.



\subsection{Evaluation Metrics}
\label{sec:Evaluation Metrics}
\textbf{BDD-X Dataset.} For the action description and justification tasks, we follow~\citep{RAG-Driver, safeauto} and adopt standard metrics including 4-gram BLEU (B4)~\citep{BLEU4}, METEOR (M)~\citep{METEPE}, and CIDEr (C)~\citep{CIDEr}. Although these metrics can be noisy on certain examples (Fig. \ref{fig:compare_scorer}), they are widely used and effective overall \citep{BDDX, RAG-Driver, safeauto}, so we retain them as our evaluation metrics for fair comparison. For the control signal prediction task, we follow~\citep{RAG-Driver, safeauto} and report the root mean square error (RMSE) for both course (degrees) and speed (m/s). We also include $A_{\sigma}$, which represents the prediction accuracy when binarized within a tolerance threshold $\sigma$ from the ground truth.

\textbf{DriveLM Dataset.} For the motion prediction task, we use three standard trajectory prediction metrics~\citep{UniAD, nuScences}, $i.e.$, average displacement error (ADE), final displacement error (FDE), and miss rate at 2 meters (MR@2m). ADE measures the mean L2 distance between the predicted and ground-truth trajectories, while FDE computes the distance at the final prediction step. MR@2m evaluates the proportion of trajectories whose final point deviates from the ground truth by more than 2 meters.

\subsection{Comparison Results}
\label{sec:comparison}

\textbf{Quantitative Results.}
Table~\ref{tab:comparison_efficiency} compares the inference efficiency of different RAG strategies. The No-RAG baseline achieves the fastest inference since it never performs retrieval. In contrast, the Always-RAG baseline retrieves at every reasoning step, resulting in the highest latency and full RAG utilization (100\%). In comparison, our ARDrive dynamically controls retrieval, activating RAG in only 66.0\% of the cases in the BDD-X test set while reducing the average inference time to 2.85 s. These results demonstrate that ARDrive effectively balances accuracy and efficiency by learning when retrieval is truly necessary.

\begin{table}[t]
\centering
\caption{Comparison of No-RAG baseline (Base (No-RAG)), Always-RAG baseline (Base (Always-RAG)), and our ARDrive on the BDD-X dataset \citep{BDDX} in terms of average inference time (s) and the ratio of using RAG (\%).}
\setlength{\abovecaptionskip}{0cm}
\setlength{\tabcolsep}{1.0mm} 
\renewcommand\arraystretch{1.1} 
\resizebox{0.7\linewidth}{!}{
\begin{tabular}{c|c|c}
\hline \toprule
\textbf{Method} & \textbf{Average Inference Time} (s) &  \textbf{The Ratio of RAG} (\%)\\  \midrule
Base (No-RAG)           & 1.64 & 0.0                                     \\ 
Base (Always-RAG)       & 3.32         & 100.0 \\ \midrule
\rowcolor{pink!20} \textbf{ARDrive (Ours)}      & 2.85         & 66.0\\ \hline \toprule
\end{tabular}}
\label{tab:comparison_efficiency}
\vspace{-0.5cm}
\end{table}

Table~\ref{tab:comparison_RAG_no_RAG_performance} presents the comparison among the No-RAG baseline, Always-RAG baseline, and our ARDrive on both BDD-X~\citep{BDDX} and DriveLM~\citep{DriveLM}.  Compared with the No-RAG and RAG baselines, ARDrive exhibits strong performance on both language-based driving explanation and numerical prediction tasks. In addition, ARDrive improves the n-gram based metrics, indicating that our LLM scorer enhances general reasoning quality rather than overfitting to a particular evaluator. These results demonstrate that ARDrive effectively unifies high-level semantic reasoning and low-level signal prediction. Combined with the efficiency results in Table~\ref{tab:comparison_efficiency}, ARDrive achieves a better balance between reasoning quality and efficiency, highlighting the advantage of our adaptive RAG.

\begin{table}[t]
\centering
\caption{Comparison of No-RAG baseline (Base (No-RAG)), Always-RAG baseline (Base (Always-RAG)), and ARDrive on the BDD-X dataset \citep{BDDX} and DriveLM dataset \citep{DriveLM, safeauto}. \textbf{Bold} and \underline{Underline} indicate the best and second-best results, respectively.}
\setlength{\abovecaptionskip}{0cm}
\setlength{\tabcolsep}{2.25mm} 
\renewcommand\arraystretch{1.1} 
\resizebox{0.85\linewidth}{!}{
\begin{tabular}{c|c|c|c|c|ccc}
\hline \toprule
\multirow{3}{*}{\textbf{Method}} & \multicolumn{4}{c|}{\textbf{BDD-X}}    & \multicolumn{3}{c}{\textbf{DriveLM}} \\ \cmidrule(lr){2-5} \cmidrule(lr){6-8}

& \multicolumn{1}{c|}{\textbf{Action}}                                & \multicolumn{1}{c|}{\textbf{Justification}}                        & \multicolumn{1}{c|}{\textbf{Speed}}                                                                         & \multicolumn{1}{c|}{\textbf{Course}}  & \multicolumn{3}{c}{\textbf{Motion}}                                                                        \\
                        & \textbf{B4}$\uparrow$  & \textbf{B4}$\uparrow$ & \textbf{RMSE}$\downarrow$    &
                        \textbf{RMSE}$\downarrow$    &
                        \textbf{ADE}$\downarrow$    & 
                        \textbf{FDE}$\downarrow$    & 
                        \textbf{MR@2m}$\downarrow$ 
                        
                        \\  \midrule
Base (No-RAG)              & 31.7                & 7.4                          & \underline{0.63} & \underline{3.94}    & 1.12 & 2.36 & \textbf{0.43}           \\
Base (Always-RAG)                 & \underline{38.1}       & \underline{9.3}                          & 0.65       & \textbf{3.85} & \underline{1.08} & \underline{2.30} & \underline{0.45} \\ \midrule
\rowcolor{pink!20} \textbf{ARDrive (Ours)}              & \textbf{38.9}    & \textbf{10.1} & \textbf{0.62}  & 4.14         & \textbf{1.03} & \textbf{2.21} & \textbf{0.43}  \\ \hline \toprule
\end{tabular}}
\label{tab:comparison_RAG_no_RAG_performance}
\vspace{-0.5cm}
\end{table}

\begin{table}[t]
\centering
\caption{Comparison of representative previous approaches \citep{ADAPT, Time-LLM, DriveGPT4, RAG-Driver, safeauto} and ARDrive on the BDD-X dataset \citep{BDDX}. ADAPT \citep{ADAPT}, Time-LLM \citep{Time-LLM}, and DriveGPT4 \citep{DriveGPT4} are No-RAG models, while RAG-Driver \citep{RAG-Driver} and SafeAuto \citep{safeauto} are Always-RAG models. \textbf{Bold} and \underline{Underline} indicate the best and second-best results, respectively.}
\setlength{\abovecaptionskip}{0cm}
\setlength{\tabcolsep}{0.25mm} 
\renewcommand\arraystretch{1.1} 
\resizebox{1.0\linewidth}{!}{
\begin{tabular}{c|ccc|ccc|cccccc|cccccc}
\hline \toprule
\multirow{2}{*}{\textbf{Method}} & \multicolumn{3}{c|}{\textbf{Action}}                                & \multicolumn{3}{c|}{\textbf{Justification}}                        & \multicolumn{6}{c|}{\textbf{Speed}}                                                                         & \multicolumn{6}{c}{\textbf{Course}}                                                                         \\
                        & \textbf{B4}$\uparrow$            & \textbf{C}$\uparrow$              & \textbf{M}$\uparrow$              & \textbf{B4}$\uparrow$            & \textbf{C}$\uparrow$              & \textbf{M}$\uparrow$              & \textbf{RMSE}$\downarrow$         & $A_{0.1}\uparrow$           & $A_{0.5}\uparrow$           & $A_{1.0}\uparrow$           & $A_{5.0}\uparrow$           & $A_{10.0}\uparrow$         & \textbf{RMSE}$\downarrow$         & $A_{0.1}\uparrow$           & $A_{0.5}\uparrow$           & $A_{1.0}\uparrow$           & $A_{5.0}\uparrow$           & $A_{10.0}\uparrow$          \\  \midrule
ADAPT \citep{ADAPT}             & 34.6          & 248          & 30.6                & \textbf{11.4}          & 103           & \textbf{15.2}                & 2.68          & 11.8          & 31.8          & 47.4 & 92.8 & 95.9 & 5.87          & 54.5          & 86.4 & 91.1 & 97.4          & 98.2          \\
Time-LLM \citep{Time-LLM}             & --          & --                & --          & --           & --          & --      & 1.17          & 21.3          & 53.1          & 74.1 & 99.7 & \textbf{99.9} & \underline{4.10}          & 65.7          & 83.5 & 89.6 & 97.6          & 98.6          \\
DriveGPT4 \citep{DriveGPT4}             & 30.0          & 214          & 29.8                & 9.4          & 103           & 14.6                & 1.09          & \underline{56.9}          & 77.8          & 88.0 & 99.0 & \underline{99.6} & 4.57          & 69.2          & 79.1 & 84.5 & 95.7          & 96.7          \\ \midrule
RAG-Driver \citep{RAG-Driver}             & 34.3          & 261          & 30.7                & \underline{11.1}          & \textbf{109}           & \underline{14.8}                & 0.69          & 51.1          & 85.5          & 94.5 & \underline{99.8} & \textbf{99.9} & 4.48          & 74.3          & \underline{88.7} & \underline{93.1} & \underline{98.3}          & \underline{99.1}          \\
SafeAuto \citep{safeauto}                & \underline{38.6} & \textbf{337} & \textbf{35.5}       & 9.4          & 96.0           & 14.0                & 0.65          & 55.5          & \underline{88.8}          & \underline{95.3}          & \underline{99.8}          & \textbf{99.9} & \textbf{3.85} & \textbf{76.3} & \textbf{89.7}          & \textbf{94.1}          & \underline{98.3}          & \textbf{99.3} \\ \midrule
\rowcolor{pink!20} \textbf{ARDrive (Ours)}             & \textbf{38.9} & \underline{316}          & \underline{35.0}                    & 10.1 & \underline{104} & 14.6           & \textbf{0.62} & \textbf{58.0} & \textbf{89.8} & \textbf{96.2}          & \textbf{99.9} & \textbf{99.9} & 4.14          & \underline{75.5}          & \textbf{89.7}          & \textbf{94.1}          & \textbf{98.5} & \textbf{99.3} \\ \hline \toprule
\end{tabular}}
\label{tab:comparison_with_others}
\vspace{-0.5cm}
\end{table}

\begin{table}[t]
\centering
\caption{Comparison of representative previous approaches \citep{UniAD, BLIPv2, DriveLM, safeauto} and ARDrive on the processed DriveLM dataset \citep{DriveLM, safeauto} \textbf{Bold} and \underline{Underline} indicate the best and second-best results, respectively.}
\setlength{\abovecaptionskip}{0cm}
\setlength{\tabcolsep}{3.0mm} 
\renewcommand\arraystretch{1.1} 
\resizebox{0.5\linewidth}{!}{
\begin{tabular}{c|ccc}
\hline \toprule
\textbf{\textbf{Method}} & \textbf{ADE}$\downarrow$ & \textbf{FDE}$\downarrow$ & \textbf{MR@2m}$\downarrow$\\  \midrule
UniAD \citep{UniAD} & 1.80 & -- & -- \\
BLIP-RT-2 \citep{BLIPv2} & 2.63 & -- & -- \\
DriveLM-Agent \citep{DriveLM} & 1.51 & -- & -- \\
SafeAuto \citep{safeauto} & 1.08 & 2.30  & \underline{0.45} \\ \midrule
\rowcolor{pink!20} \textbf{ARDrive (Ours)}      & \textbf{1.03} & \textbf{2.21} & \textbf{0.43} \\ \hline \toprule
\end{tabular}}
\label{tab:comparison_drivelm}
\vspace{-0.5cm}
\end{table}

Table~\ref{tab:comparison_with_others} compares ARDrive with representative previous approaches on the BDD-X dataset~\citep{BDDX}. Among No-RAG models, ADAPT~\citep{ADAPT} and DriveGPT4~\citep{DriveGPT4} obtain competitive results but lack access to external knowledge, which limits their overall performance. The Always-RAG models (RAG-Driver~\citep{RAG-Driver} and SafeAuto~\citep{safeauto}) improve several driving explanation metrics by adopting RAG at every step. In contrast, ARDrive achieves the best or second-best performance on most metrics and clearly surpasses all previous approaches on speed prediction. For course prediction, ARDrive attains better accuracy on most metrics while remaining competitive in RMSE. Table~\ref{tab:comparison_drivelm} further reports results on the processed DriveLM dataset~\citep{DriveLM, safeauto} for the motion prediction task. ARDrive achieves the best performance across all metrics. These results jointly confirm that ARDrive is effective on both high-level and low-level tasks.

\subsection{Ablation Study}
\label{sec:ablation}

\begin{table}[!htb]
\centering
\caption{Ablation study on the progressive training strategies of ARDrive on the BDD-X dataset \citep{BDDX}. \textbf{Bold} and \underline{Underline} indicate the best and second-best results, respectively.}
\setlength{\abovecaptionskip}{0cm}
\setlength{\tabcolsep}{1.5mm} 
\renewcommand\arraystretch{1.1} 
\resizebox{1.0\linewidth}{!}{
\begin{tabular}{c|c|c|c|c|c|c}
\hline \toprule
\multirow{2}{*}{\textbf{Method}} & \multicolumn{1}{c|}{\textbf{Action}}                                & \multicolumn{1}{c|}{\textbf{Justification}}                        & \multicolumn{1}{c|}{\textbf{Speed}}                                                                         & \multicolumn{1}{c|}{\textbf{Course}}  
 & \multicolumn{1}{c|}{\textbf{Average Inference Time} (s)} & \multicolumn{1}{c}{\textbf{The Ratio of RAG} (\%)} \\
                        & \textbf{B4}$\uparrow$                          & \textbf{B4}$\uparrow$                       & \textbf{RMSE}$\downarrow$                  & \textbf{RMSE}$\downarrow$  & &                   \\  \midrule
Base (No-RAG)            & 31.7                          & 7.4                          & \underline{0.63}           & \textbf{3.94}         & 1.64 & 0            \\
Base+SFT                  & \underline{36.9}        & \underline{9.0}                & 0.64     & \underline{3.96} & 2.89         & 67.8 \\ \midrule
\rowcolor{pink!20} Base+SFT+RL               & \textbf{38.9}                    & \textbf{10.1}             & \textbf{0.62}  & 4.14   & 2.85         & 66.0 \\ \hline \toprule
\end{tabular}}
\label{tab:ablation_training}
\vspace{-0.5cm}
\end{table}

\begin{table}[!htb]
\centering
\caption{Ablation study on our LLM scorer on the BDD-X dataset \citep{BDDX} in terms of the action and justification predictions.}
\setlength{\abovecaptionskip}{0cm}
\setlength{\tabcolsep}{4.0mm} 
\renewcommand\arraystretch{1.1} 
\resizebox{0.6\linewidth}{!}{
\begin{tabular}{c|c|c|c}
\hline \toprule
\multirow{2}{*}{\textbf{Method}} & \multirow{2}{*}{\textbf{LLM scorer}} & \multicolumn{1}{c|}{\textbf{Action}}                                & \multicolumn{1}{c}{\textbf{Justification}}                                                                                        \\
                        & & \textbf{B4}$\uparrow$                          & \textbf{B4}$\uparrow$                                          \\  \midrule
Base (No-RAG)           & & 31.7                          & 7.4                                                         \\ \midrule
Base+SFT       &         & 36.1        & 8.8           \\
\rowcolor{pink!20} Base+SFT       & \checkmark        & \textbf{36.9}        & \textbf{9.0}                       \\ \midrule

Base+SFT+RL      &         & 37.5        & 9.3            \\
\rowcolor{pink!20} Base+SFT+RL   & \checkmark           & \textbf{38.9}                  & \textbf{10.1}                \\ \hline \toprule
\end{tabular}}
\label{tab:ablation_LLM_scorer}
\vspace{-0.2cm}
\end{table}

\textbf{Effects of the two-stage training.}
Table~\ref{tab:ablation_training} shows that adding the SFT stage on top of the Base (No-RAG) model improves both action and justification scores, indicating that SFT provides effective initial RAG awareness. Introducing the RL stage further gives the best B4 and lowers speed errors, which means RL refines RAG decisions and boosts performance. Additionally, SFT improves reasoning but increases inference time due to more frequent RAG calls. RL further improves reasoning under a lower RAG usage ratio, suggesting that it refines the utility of retrieval decisions.


\textbf{Effects of the LLM scorer.} Table~\ref{tab:ablation_LLM_scorer} evaluates the impact of the LLM-based semantic scorer. We report only action and justification results, as the LLM scorer operates on high-level reasoning outputs. During SFT, the LLM scorer is used for automatic labeling by evaluating reasoning quality. Without it, reasoning scores are obtained by averaging traditional metrics. Incorporating the LLM scorer consistently improves SFT performance. During RL, the LLM scorer serves as the reward model, and replacing it with traditional metrics leads to clear performance degradation. These results demonstrate that the LLM-based reward provides more faithful optimization signals. Moreover, potential bias and noise from the LLM scorer do not introduce noticeable negative effects during training.

\begin{table}[!htb]
\centering
\caption{Comparison between ARDrive and random retrieval under a matched RAG activation ratio on the BDD-X dataset \citep{BDDX}. Three random seeds are used to generate independent retrieval assignments. \textbf{Bold} and \underline{Underline} indicate the best and second-best results, respectively.}
\setlength{\abovecaptionskip}{0cm}
\setlength{\tabcolsep}{3.0mm}
\renewcommand\arraystretch{1.1}
\resizebox{0.8\linewidth}{!}{
\begin{tabular}{c|c|c|c|c|c}
\hline \toprule
\multirow{2}{*}{\textbf{Method}} 
& \multicolumn{1}{c|}{\textbf{Action}} 
& \multicolumn{1}{c|}{\textbf{Justification}} 
& \multicolumn{1}{c|}{\textbf{Speed}} 
& \multicolumn{1}{c|}{\textbf{Course}} 
& \multicolumn{1}{c}{\textbf{RAG Ratio} (\%)} \\
& \textbf{B4}$\uparrow$ 
& \textbf{B4}$\uparrow$ 
& \textbf{RMSE}$\downarrow$ 
& \textbf{RMSE}$\downarrow$ 
& \\
\midrule
Random-Gate (Seed 1) & 34.0 & 8.2 & 0.64 & \underline{4.15} & 66.0 \\
Random-Gate (Seed 2) & \underline{34.5} & 8.6 & 0.64 & \underline{4.15} & 66.0 \\
Random-Gate (Seed 3) & 34.1 & \underline{8.7} & \underline{0.63} & \textbf{4.14} & 66.0 \\ \midrule
\rowcolor{pink!20}
\textbf{ARDrive (Learned Gate)} & \textbf{38.9} & \textbf{10.1} & \textbf{0.62} & \textbf{4.14} & 66.0 \\
\hline \toprule
\end{tabular}}
\label{tab:random_gate}
\vspace{-0.3cm}
\end{table}

\textbf{Effectiveness of learned retrieval decisions.}
To isolate the contribution of retrieval decisions, we compare ARDrive with Random-Gate under the same model and matched RAG ratio (66.0\%). As shown in Table~\ref{tab:random_gate}, ARDrive consistently outperforms all three random seeds on Action and Justification, while achieving the best Speed RMSE and matching the best Course RMSE. These results demonstrate that ARDrive's learned gate selects more beneficial retrieval opportunities.
\vspace{-0.3cm}

\begin{table}[!htb]
\centering
\caption{Comparison between strong-teacher distillation and ARDrive on the BDD-X test set \citep{BDDX}. \textbf{Bold} and \underline{Underline} indicate the best and second-best results, respectively.}
\setlength{\abovecaptionskip}{0cm}
\setlength{\tabcolsep}{2.5mm}
\renewcommand\arraystretch{1.1}
\resizebox{0.8\linewidth}{!}{
\begin{tabular}{c|c|c|c|c|c}
\hline \toprule
\multirow{2}{*}{\textbf{Method}}
& \multicolumn{1}{c|}{\textbf{Action}}
& \multicolumn{1}{c|}{\textbf{Justification}}
& \multicolumn{1}{c|}{\textbf{Speed}}
& \multicolumn{1}{c|}{\textbf{Course}}
& \multicolumn{1}{c}{\textbf{RAG Ratio} (\%)} \\
& \textbf{B4}$\uparrow$
& \textbf{B4}$\uparrow$
& \textbf{RMSE}$\downarrow$
& \textbf{RMSE}$\downarrow$
& \\
\midrule
Teacher Distillation (w/o Reasoning) & 32.9 & 8.0 & 0.65 & 4.71 & 98.8 \\
Teacher Distillation (w/ Reasoning) & 32.7 & 7.4 & 0.67 & 4.61 & 93.8 \\ \midrule
\rowcolor{pink!20}ARDrive (SFT) & \underline{36.9} & \underline{9.0} & \underline{0.64} & \textbf{3.96} & \underline{67.8} \\
\rowcolor{pink!20}
\textbf{ARDrive (SFT+RL)} & \textbf{38.9} & \textbf{10.1} & \textbf{0.62} & \underline{4.14} & \textbf{66.0} \\
\hline \toprule
\end{tabular}}
\label{tab:teacher_distillation}
\vspace{-0.3cm}
\end{table}

\textbf{Comparison with strong-teacher distillation.}
We employ Qwen3.8-Flash~\citep{qwen3.8}, a large-capacity multimodal MoE model with 125B main-model parameters, 51B additional N-gram embedding parameters, and 512 experts, to generate retrieval decisions with or without reasoning traces. For a fair comparison, all methods share the same settings and BDD-X ground-truth response targets. The teacher receives the same visual observations, ego-state information, and task prompt as the student. For reasoning distillation, the rationale tokens following the gate token are additionally included in the student training loss. As shown in Table~\ref{tab:teacher_distillation}, ARDrive consistently outperforms teacher-distilled variants while using substantially less retrieval. This demonstrates the advantage of optimizing retrieval decisions based on the target model's actual task utility.

\section{Conclusion}
\label{sec:Conclusion}

We propose ARDrive, an RAG-aware framework that enables autonomous driving agents to dynamically determine when RAG is necessary through a two-stage training strategy. Extensive experiments demonstrate that ARDrive significantly improves inference efficiency while achieving competitive performance compared to conventional always-RAG approaches.


\section*{AI Usage Disclosure}
Generative AI tools were used only for code checking, manuscript language refinement, and organizational suggestions. They were not involved in the development of the methodology, experimental design, hypothesis formulation, implementation of the proposed method, or interpretation of experimental results. All AI-assisted outputs were manually reviewed and verified by the authors. The authors take full responsibility for the final manuscript, including all text, claims, code, and other AI-assisted content.

\bibliography{iclr2027_conference}
\bibliographystyle{iclr2027_conference}


\newpage
\appendix
\section*{Appendix}

\section{More Quantitative Analysis of Label Quality}
We manually audited a random 10\% subset of the pseudo-labeled BDD-X training set. Each sample was independently reviewed by 5 annotators, who were shown the {gt, RAG output, No-RAG output} triplet and asked to decide whether the auto-assigned label was correct. The final agreement between the automatic label and the majority human judgment is 99\% for action and 92\% for justification.

\subsection{Implementation Details}
\label{sec:Implementation Details}
\subsubsection{Comparison Methods}
On the \textbf{BDD-X} dataset~\citep{BDDX}, we compare ARDrive with several representative approaches:  
\begin{itemize}
    \item \textbf{ADAPT}~\citep{ADAPT}, a state-of-the-art video transformer framework that separately models high-level reasoning and low-level control through dual-branch prediction.  
    \item \textbf{Time-LLM}~\citep{Time-LLM}, a reprogrammed large language model for time-series forecasting that converts numerical inputs into text-like patches for unified sequence modeling.  
    \item \textbf{DriveGPT4}~\citep{DriveGPT4}, the first multimodal large language model (MLLM) for autonomous driving that jointly generates high-level reasoning and low-level control in an end-to-end manner.  
    \item \textbf{RAG-Driver}~\citep{RAG-Driver}, a RAG-enhanced generation framework that employs triplet loss to align multimodal driving representations and improve reasoning transparency.  
    \item \textbf{SafeAuto}~\citep{safeauto}, a recent RAG-based driving model that introduces a safety-oriented memory retrieval mechanism to provide contextually relevant external knowledge for decision making.  
\end{itemize}

In addition, on the \textbf{processed DriveLM} dataset~\citep{DriveLM, safeauto}, we compare ARDrive with leading multimodal reasoning and motion prediction methods:  
\begin{itemize}
    \item \textbf{UniAD}~\citep{UniAD}, the state-of-the-art unified perception–prediction–planning framework on nuScenes~\citep{nuScences}. We adopt a single-frame variant for a fair comparison on the processed DriveLM.  
    \item \textbf{BLIP-RT-2}, a BLIP-2~\citep{BLIPv2}-based baseline fine-tuned on DriveLM using trajectory tokenization as proposed in RT-2~\citep{RT-2}.  
    \item \textbf{DriveLM-Agent}~\citep{DriveLM}, a graph-based visual question answering model that performs joint high-level reasoning and motion prediction through structured multimodal context modeling.  
\end{itemize}

\subsubsection{Training Details}
ARDrive is built upon Video-LLaVA-7B~\citep{video-llava}, and the RAG engine follows the implementation of SafeAuto~\citep{safeauto}. It implements adaptive retrieval through autoregressively generated task-specific control tokens (e.g., \texttt{[RAG]} / \texttt{[NO\_RAG]}), which trigger retrieval or direct response generation, respectively. During SFT, full-parameter fine-tuning jointly optimizes the VLM and control-token embeddings, using retrieval pseudo-labels and original ground-truth responses as gate and response targets, respectively. RAG and No-RAG conditions share identical preceding ground-truth dialogue histories, differing only in the retrieved experiences provided for the current turn. During RL, GRPO~\cite{GRPO} further optimizes the shared VLM parameters using control-token probabilities and task-performance rewards. Specifically, on BDD-X~\cite{BDDX}, the general reward formulation in the main text is instantiated for signal prediction using an equal-weight average of Speed and Course squared errors:
\begin{equation}
E_{\mathrm{signal}} =
\frac{1}{2}\left[
(\hat{v}-v_{\mathrm{GT}})^2+
(\hat{c}-c_{\mathrm{GT}})^2
\right],
\end{equation}
followed by an exponential reward kernel:
\begin{equation}
R_{\mathrm{signal}} =
\exp\left(-E_{\mathrm{signal}}\right),
\end{equation} No additional normalization is applied, as Speed and Course have comparable numerical scales in BDD-X~\cite{BDDX}. In contrast, SFT retrieval labels are assigned by directly comparing the corresponding RAG and No-RAG RMSE values, without additional score conversion. To prevent retrieval leakage, all samples from the query's source video are excluded from its retrieval candidates. At test time, ARDrive uses greedy decoding (\texttt{do\_sample=False}) to generate a single response per turn, without candidate sampling, reward computation, or reranking. The reported inference latency includes VLM generation and retrieval-conditioned generation when RAG is activated, but excludes RL-specific operations.

All experiments are conducted on two H100 GPUs. In the SFT stage, ARDrive is trained for 2 epochs with a learning rate of $2\times10^{-5}$ and a per-GPU batch size of 8. The pretrained weights from this stage are then used to initialize the RL stage. During RL training, we use the AdamW optimizer with a learning rate of $1\times10^{-6}$, mixed-precision training, and DeepSpeed ZeRO-2 with CPU offloading. We adopt GRPO with group size $n=4$ and set the per-GPU batch size to 1. The LLM scorer (Qwen-Max \citep{qwen}) uses greedy decoding with temperature $0$ for both SFT labeling and RL reward computation, so that the scores are deterministic. The RL stage is also trained for 2 epochs. The KL regularization weight $\lambda$ and RAG cost $c_k$ are set to $1.5\times10^{-1}$ and $5\times10^{-2}$, respectively. Ablations on these hyper-parameters are provided in the supplementary material.

\begin{figure}[!htb]
  \centering
  \includegraphics[width=0.8\linewidth]{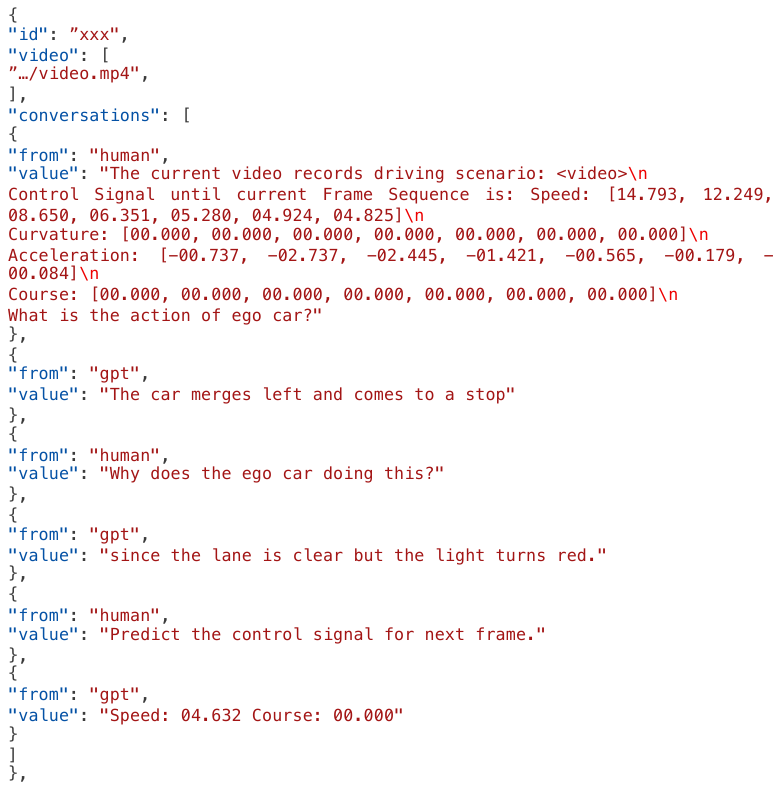}
   \caption{
    A data sample from the BDD-X dataset \citep{BDDX}.
    }

   \label{fig:data}
\end{figure}

\begin{figure}[!htb]
  \centering
  \includegraphics[width=0.8\linewidth]{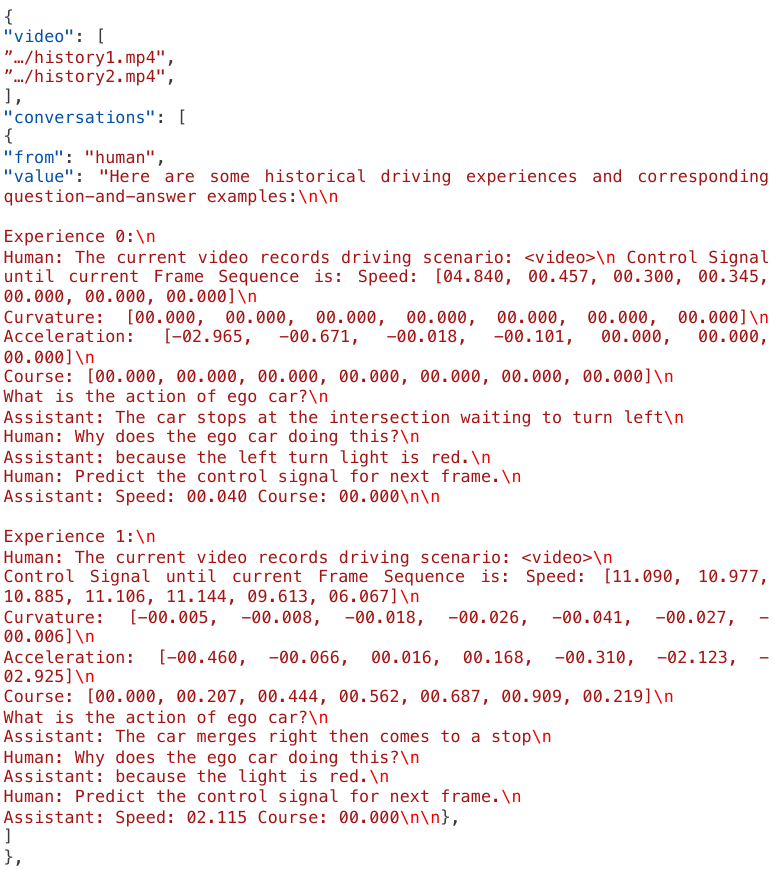}
   \caption{
    Visualization of the retrieved knowledge from the RAG engine \citep{safeauto} for the data sample in Fig. \ref{fig:data}.
    }

   \label{fig:knowledge}
\end{figure}

For multi-turn interactions in BDD-X \citep{BDDX}, we train one GRPO \citep{GRPO} step per turn. At each turn, we sample a group of candidates from $\pi_{\text{old}}$, compute outcome-based rewards for each candidate , and perform group-normalized GRPO updates with KL regularization. The highest-scoring candidate at turn $t$ is then committed to the dialog history and becomes input to turn $t{+}1$. Fig.~\ref{fig:data} shows a data sample in BDD-X \citep{BDDX}. When the RAG triggers at any turn, we inject the  corresponding history experience (Fig. \ref{fig:knowledge}) obtained from the RAG engine \citep{safeauto} for that turn to obtain the answer. To avoid redundancy and additional latency, once retrieval has been triggered for a sample, later turns do not re-inject the same knowledge. For reporting the RAG usage rate, a dialog is counted as RAG-used if retrieval is triggered at least once. Otherwise it is counted as No-RAG.

\subsubsection{Details of the RAG Engine}

Following SafeAuto~\citep{safeauto}, we adopt a multimodal RAG pipeline that builds a unified embedding over video, control signals, and environmental predicates, and retrieves the top$\,K$ most similar past driving experiences from a database constructed on the training split. Each modality is projected by a four-layer MLP to a shared dimension, and then linearly fused with learned weights to form the unified query embedding. The MLP projectors are trained with ranking-by-text objective of SafeAuto~\citep{safeauto}. At inference, we use the unified query embedding to retrieve the top$\,K$ similar experiences from the database and concatenate the retrieved context with the current prompt for the model to answer. Unless otherwise specified, we match SafeAuto’s settings, \emph{i.e.}, \textit{K}$\,{=}\,2$ on BDD-X and \textit{K}$\,{=}\,1$ on DriveLM. Notably, the RAG engine itself is not the core of our work since we focus on the adaptive RAG strategy.

\subsection{More Ablation Results}
\label{sec:more ablation}
\textbf{Effect of the SFT+RL pipeline.} The adaptive retrieval strategy in ARDrive is not independent of the SFT+RL pipeline. This pipeline is the mechanism that enables the model to learn the policy, \emph{i.e.}, the SFT stage provides the initial perception-and-reasoning capability together with RAG-awareness supervision, while the RL stage further refines the retrieval policy and improves robustness to imperfect pseudo labels. To examine whether the gains mainly come from the extra training stages alone, we conducted an additional experiment in which we applied GRPO to the SFT-trained Always-RAG model while keeping retrieval always on. The results on the BDD-X test set are shown in Table~\ref{tab:sft_rl}. Applying GRPO to the Always-RAG baseline brings only limited gains and does not reproduce the improvements of ARDrive. This suggests that the benefit cannot be explained by the additional training pipeline alone. Instead, the gain comes from learning an adaptive retrieval policy through this pipeline.

\begin{table}[!htb]
\centering
\caption{Performance comparison of Base (Always-RAG, SFT only), Base (Always-RAG, SFT+GRPO), and ARDrive on the BDD-X dataset \citep{BDDX}. We report BLEU-4 for action and justification prediction, and RMSE for speed and course prediction.}
\setlength{\abovecaptionskip}{0cm}
\setlength{\tabcolsep}{1.0mm}
\renewcommand\arraystretch{1.1}
\resizebox{0.9\linewidth}{!}{
\begin{tabular}{c|c|c|c|c}
\hline \toprule
\textbf{Method} 
& \textbf{Action B4} $\uparrow$ 
& \textbf{Justification B4} $\uparrow$ 
& \textbf{Speed RMSE} $\downarrow$ 
& \textbf{Course RMSE} $\downarrow$ \\ 
\midrule
Base (Always-RAG, SFT only)  & 38.1 & 9.3  & 0.65 & 3.85 \\ 
Base (Always-RAG, SFT+GRPO)  & 38.4 & 9.5  & 0.69 & 3.85 \\ 
\midrule
\rowcolor{pink!20} 
\textbf{ARDrive (Ours)}      & \textbf{38.9} & \textbf{10.1} & \textbf{0.62} & 4.14 \\ 
\hline \toprule
\end{tabular}}
\label{tab:sft_rl}
\end{table}

\textbf{High-level performance on the processed DriveLM dataset \citep{safeauto}.} The processed DriveLM test split used in prior work does not provide public high-level annotations. Luckily, the released training split does include such annotations. To address this concern, we additionally used the released high-level annotations from the DriveLM training data to construct a held-out split (3000 train / 447 test) for supplementary evaluation on richer reasoning tasks. On this held-out split, we evaluate Safe Action prediction using BLEU-4, Behavior prediction using accuracy, and also report motion prediction for completeness. The 447 held-out DriveLM samples are excluded from the retrieval database, pseudo-label generation, retrieval encoder/projector training, SFT, and RL, and are reserved exclusively for evaluation. The results in Table \ref{tab:comparison_dirvelm_highlevel} show that the adaptive-RAG benefit also extends to high-level reasoning tasks on this split. ARDrive outperforms both No-RAG and Always-RAG baselines on Safe Action and Behavior, while also maintaining the best motion-prediction performance. Additionally, the results also suggest that always-on retrieval is not uniformly optimal on this held-out split.

Besides, we investigate the contribution of RL from three complementary aspects, \emph{i.e.}, overall task performance, semantic response quality, and retrieval decision quality. Our results further separate response generation and adaptive retrieval.

\begin{table}[!htb]
\centering
\caption{Semantic response quality and human gate agreement before and after RL optimization.}
\setlength{\abovecaptionskip}{0cm}
\setlength{\tabcolsep}{4.0mm}
\renewcommand\arraystretch{1.1}
\resizebox{0.7\linewidth}{!}{
\begin{tabular}{c|c|c|c}
\hline \toprule
\textbf{Method} & \textbf{Action} & \textbf{Justification} & \textbf{Human Gate Agreement} \\
\midrule
SFT & 0.86 & 0.52 & 61.7\% \\
\rowcolor{pink!20}
\textbf{SFT+RL} & \textbf{0.88} & \textbf{0.53} & \textbf{64.2\%} \\
\hline \toprule
\end{tabular}}
\label{tab:rl_semantic}

\end{table}

\begin{table}[!htb]
\centering
\caption{Controlled gate-replacement experiments to disentangle the effects of generator and gate optimization on the BDD-X dataset. All settings use a matched RAG ratio of 66.0\%.}
\setlength{\abovecaptionskip}{0cm}
\setlength{\tabcolsep}{2.5mm}
\renewcommand\arraystretch{1.1}
\resizebox{0.75\linewidth}{!}{
\begin{tabular}{c|c|c|c|c|c}
\hline \toprule
\textbf{Setting} & \textbf{Action} & \textbf{Justification} & \textbf{Speed} & \textbf{Course} & \textbf{RAG Ratio} \\
& \textbf{B4}$\uparrow$ & \textbf{B4}$\uparrow$ & \textbf{RMSE}$\downarrow$ & \textbf{RMSE}$\downarrow$ & (\%) \\
\midrule
SFT Generator + SFT Gate & 36.2 & 8.6 & \underline{0.63} & \textbf{4.06} & 66.0 \\
RL Generator + SFT Gate & \underline{37.7} & \underline{9.1} & 0.64 & 4.16 & 66.0 \\ \midrule
\rowcolor{pink!20}
\textbf{RL Generator + RL Gate} & \textbf{38.9} & \textbf{10.1} & \textbf{0.62} & \underline{4.14} & 66.0 \\
\hline \toprule
\end{tabular}}
\label{tab:rl_gate_replacement}
\vspace{-0.3cm}
\end{table}

As shown in Table~\ref{tab:ablation_training} in the main manuscript, RL further improves Action B4 from 36.9 to 38.9, Justification B4 from 9.0 to 10.1, and Speed RMSE from 0.64 to 0.62, while maintaining a similar RAG ratio (67.8\% vs. 66.0\%). These results demonstrate the overall benefits of RL optimization

To evaluate response quality beyond traditional lexical metrics, we use GPT-6.1 Sol High~\citep{gpt61sol} as an independent semantic evaluator. As shown in Table~\ref{tab:rl_semantic}, RL improves semantic scores for both Action and Justification. Human Gate Agreement on non-neutral cases also increases from 61.7\% to 64.2\%, suggesting improvements in both response quality and retrieval decisions.

To isolate the contributions of response generation and retrieval decisions, we conduct a controlled gate-replacement experiment. We match the RAG ratio at 66.0\% by sampling SFT Gate decisions. As shown in Table~\ref{tab:rl_gate_replacement}, replacing the SFT Generator with the RL Generator improves Action and Justification B4. Furthermore, with the RL Generator fixed, replacing the SFT Gate with the RL Gate improves all four task metrics. These results demonstrate that RL enhances both response generation and retrieval decision quality, with the optimized gate providing additional performance gains.

\begin{table}[!htb]
\centering
\caption{Performance comparison of Base (No-RAG), Base (Always-RAG), and ARDrive in terms of safe action prediction, behavior prediction, and motion forecasting on the processed DriveLM~\citep{safeauto} dataset. We report BLEU-4 for safe action prediction, accuracy for behavior prediction, and ADE/FDE for motion forecasting.}
\setlength{\abovecaptionskip}{0cm}
\setlength{\tabcolsep}{1.0mm}
\renewcommand\arraystretch{1.1}
\resizebox{0.8\linewidth}{!}{
\begin{tabular}{c|c|c|c|c}
\hline \toprule
\textbf{Method} 
& \textbf{Safe Action B4} $\uparrow$ 
& \textbf{Behavior Acc} $\uparrow$ 
& \textbf{Motion ADE} $\downarrow$ 
& \textbf{Motion FDE} $\downarrow$ \\ 
\midrule
Base (No-RAG)      & \textbf{0.41} & 0.63 & 1.83 & 3.58 \\ 
Base (Always-RAG)  & 0.39          & 0.62 & 2.39 & 4.45 \\ 
\midrule
\rowcolor{pink!20}
\textbf{ARDrive (Ours)} & \textbf{0.41} & \textbf{0.65} & \textbf{1.56} & \textbf{3.16} \\ 
\hline \toprule
\end{tabular}}
\label{tab:comparison_dirvelm_highlevel}
\end{table}

\textbf{Effect of the hyper-parameter $\lambda$}.
The hyper-parameter $\lambda$ controls the strength of KL regularization toward the SFT reference policy. 
A very small $\lambda$ allows the RL stage to freely chase the reward model, which may lead to overfitting and unstable behavior, while an excessively large $\lambda$ constrains the policy to stay too close to the SFT model and reduces the effective benefit of RL fine-tuning \citep{GRPO}. 
Table~\ref{tab:ablation_lambda} reports the effect of $\lambda$. When $\lambda = 0$, the policy is unconstrained by KL and tends to overuse RAG, yielding the highest RAG activation ratio of $72.5\%$ and worse semantic performance compared with $\lambda = 0.15$. In this setting, the course RMSE reaches its lowest value, suggesting that an aggressive RL update may overfit the steering signal while sacrificing high-level reasoning quality and RAG efficiency. Introducing a moderate KL weight $\lambda = 0.15$ improves overall performance and reduces speed RMSE, while also lowering the RAG ratio to $66.0\%$, which is below the SFT RAG ratio of $67.8\%$. Here the course RMSE slightly increases to $4.14$, reflecting a small trade-off on steering accuracy in exchange for more stable and efficient reasoning. When $\lambda$ is further increased to $0.30$, the behavior is pulled back closer to the SFT policy, with a RAG ratio of $68.3\%$ and  degraded semantic metrics. Overall, $\lambda = 0.15$ provides a good trade-off between leveraging RL improvements, controlling RAG usage, and staying sufficiently close to the SFT reference.

\begin{table}[!htb]
\centering
\caption{Ablation study on the hyper-parameter $\lambda$ on the BDD-X dataset.}
\setlength{\abovecaptionskip}{0cm}
\setlength{\tabcolsep}{2.5mm} 
\renewcommand\arraystretch{1.1} 
\resizebox{0.6\linewidth}{!}{
\begin{tabular}{c|c|c|c|c|c}
\hline \toprule
\multirow{2}{*}{$\lambda$} & \multicolumn{1}{c|}{Action}                                & \multicolumn{1}{c|}{Justification}                        & \multicolumn{1}{c|}{Speed}                                                                         & \multicolumn{1}{c|}{Course}   &  \multicolumn{1}{c}{RAG ratio}                                                                    \\
                        & B4$\uparrow$                         & B4$\uparrow$                       & RMSE$\downarrow$                  & RMSE$\downarrow$ & \%                  \\  \midrule
0            & 38.4    & 9.7               & 0.64      & 3.85           & 72.5                    \\ \midrule
0.15            & 38.9                     & 10.1             & 0.62  & 4.14  & 66.0 \\ \midrule
0.30             & 38.3  & 9.6           & 0.63  & 4.01   & 68.3 \\ \hline \toprule
\end{tabular}}
\label{tab:ablation_lambda}
\end{table}

\textbf{Effect of the hyper-parameter $c_k$}.
The hyper-parameter $c_k$ controls the cost for invoking RAG in the reward function. A larger $c_k$ makes each RAG call more expensive, which in principle encourages the policy 
to invoke RAG only when the expected performance improvement justifies the additional cost and to skip RAG in simpler cases. Table~\ref{tab:ablation_ck} reports the effect of the RAG cost $c_k$. When $c_k$ increases from $0$ to $0.05$, the main task metrics remain essentially unchanged, while the RAG activation ratio slightly decreases from $67.0\%$ to $66.0\%$. This indicates that a small cost mainly acts as a mild regularizer that discourages unnecessary RAG calls without altering the overall behavior of the policy. When $c_k$ is further increased to $0.50$, the RAG ratio is reduced more noticeably to $63.7\%$, but we also observe a slight degradation in justification. These results suggest that overly penalizing RAG can make the agent overly conservative and start to harm reasoning quality in complex situations. We therefore adopt $c_k = 0.05$ as a balanced choice between performance and RAG efficiency.

\begin{table}[!htb]
\centering
\caption{Ablation study on the hyper-parameter $c_k$ on the BDD-X dataset.}
\setlength{\abovecaptionskip}{0cm}
\setlength{\tabcolsep}{2.5mm} 
\renewcommand\arraystretch{1.1} 
\resizebox{0.6\linewidth}{!}{
\begin{tabular}{c|c|c|c|c|c}
\hline \toprule
\multirow{2}{*}{$c_k$} & \multicolumn{1}{c|}{Action}                                & \multicolumn{1}{c|}{Justification}                        & \multicolumn{1}{c|}{Speed}                                                                         & \multicolumn{1}{c|}{Course}   &  \multicolumn{1}{c}{RAG ratio}                                                                    \\
                        & B4$\uparrow$                          & B4$\uparrow$                       & RMSE$\downarrow$                  & RMSE$\downarrow$ & \%                  \\  \midrule
0            & 38.8    & 9.8               & 0.62      & 4.13           & 67.0                    \\ \midrule
0.05            & 38.9          & 10.1            & 0.62  & 4.14  & 66.0\\ \midrule
0.50                    & 38.4  & 9.7          & 0.62  & 4.18   & 63.7 \\ \hline \toprule
\end{tabular}}
\label{tab:ablation_ck}
\end{table}

\textbf{Effect of the different LLM scorer}.
Table~\ref{tab:ablation_llm} compares ARDrive and the No-RAG baseline under five different LLM scorers. For each scorer, we feed the model prediction and the corresponding ground truth for 1,000 randomly selected BDD-X test instances and obtain a normalized semantic similarity score, which is then averaged over these 1,000 instances.
Across Qwen-Max~\citep{qwen}, Claude Sonnet~4~\citep{claude4}, DeepSeek-R1~\citep{deepseekai2025deepseekr1incentivizingreasoningcapability}, Gemini~2.5 Pro~\citep{gemini} and GPT-5~\citep{openai2025gpt5}, ARDrive consistently achieves higher scores than the No-RAG baseline. Additionally, scores from different LLM remains relatively consistent. These results indicate that different LLM scorers provide consistent assessments, which suggests that our framework is not tailored to a specific LLM but remains effective under different LLM evaluators.

\begin{table}[!htb]
\centering
\caption{Ablation study on different LLM scorers.
Each scorer evaluates the semantic similarity between the model prediction and the ground truth on 1,000 randomly selected BDD-X test instances.}
\setlength{\abovecaptionskip}{0cm}
\setlength{\tabcolsep}{1.0mm} 
\renewcommand\arraystretch{1.1} 
\resizebox{0.6\linewidth}{!}{
\begin{tabular}{c|cc|cc}
\hline\toprule
\multirow{2}{*}{LLM Scorer} & \multicolumn{2}{c|}{ARDrive}                 & \multicolumn{2}{c}{Base (No-RAG)}       \\
                           & Action               & Justification         & Action               & Justification        \\ \midrule
Qwen-Max \citep{qwen}                  & 0.82                 & 0.40                  & 0.66                 & 0.38                 \\
Claude Sonnet 4 \citep{claude4}           & 0.80                 & 0.41                  & 0.63                 & 0.37                 \\
DeepSeek-R1 \citep{deepseekai2025deepseekr1incentivizingreasoningcapability}               & 0.80                 & 0.45                  & 0.60                 & 0.40                 \\
Gemini 2.5 Pro \citep{gemini}            & 0.83                 & 0.44                  & 0.64                 & 0.37                 \\
GPT-5 \citep{openai2025gpt5}                     & 0.82                 & 0.40                  & 0.63                 & 0.35 \\ \hline \toprule
\end{tabular}}
\label{tab:ablation_llm}
\end{table}

Notably, we adopt conventional metrics (BLEU-4 \citep{BLEU4}, METEOR \citep{METEPE}, and CIDEr \citep{CIDEr}) as the main evaluation criteria in our main experiments.
These metrics are widely adopted in previous work~\citep{safeauto, RAG-Driver, BDDX} and have been shown to be effective on evaluating high-level predictions, even though they can be imperfect in certain corner cases.
Moreover, since ARDrive leverages an LLM-based scorer during training, using an LLM-based evaluation could introduce unfair bias in favor of our method and blur the boundary between training signal and evaluation metric, especially given that different LLM scorers exhibit differences in their score scales.
Therefore, we treat LLM-based scores as a complementary robustness analysis that corroborates the advantage of ARDrive, while using standard n-gram based metrics as the main evaluation metrics for quantitative comparison in the main manuscript.

\textbf{Effect of the scale of the knowledge base in the RAG engine.} We evaluated ARDrive under different knowledge base (KB) sizes from 1k to 16k entries in Table \ref{tab:ablation_training_entries_bddx}. On BDD-X \citep{BDDX}, we find that around 13k entries are already sufficient, and increasing the KB size to 16k brings only marginal benefit. We used 16k in the paper to follow previous works~\citep{RAG-Driver, safeauto}. When the KB is too small (1k entries), RAG quality is poor, so the learned policy almost never activates RAG (1.7\%), and the performance remains close to the No-RAG baseline. With 8k entries, RAG becomes more useful, and the model correspondingly starts to invoke RAG much more often (36.5\%), together with improved performance. At 13k entries, the results are already very close to those with 16k entries, both in task metrics and in RAG ratio, suggesting that the retrieval pool is already sufficiently rich for this dataset. This is also consistent with the design logic of ARDrive. The gating policy is not learned as a function of KB size itself, but as a function of the retrieval benefit for the current context. Therefore, we do not expect a simple monotonic scaling law with the number of entries alone. A larger KB would increase RAG usage only if it actually improves retrieval quality and makes retrieval more beneficial for the current query.

\begin{table}[!htb]
\centering
\caption{Ablation study of ARDrive with different numbers of training entries on the BDD-X dataset \citep{BDDX}. We report BLEU-4 for action and justification prediction, RMSE for speed and course prediction, and the ratio of using RAG.}
\setlength{\abovecaptionskip}{0cm}
\setlength{\tabcolsep}{1.0mm}
\renewcommand\arraystretch{1.1}
\resizebox{0.95\linewidth}{!}{
\begin{tabular}{c|c|c|c|c|c}
\hline \toprule
\textbf{Method} 
& \textbf{Action B4} $\uparrow$ 
& \textbf{Justification B4} $\uparrow$ 
& \textbf{Speed RMSE} $\downarrow$ 
& \textbf{Course RMSE} $\downarrow$ 
& \textbf{RAG Ratio} \\ 
\midrule
Base (No-RAG)           & 31.7 & 7.4  & 0.63 & 3.94 & 0.0\%  \\ 
ARDrive (1k entries)    & 31.9 & 7.7  & 0.64 & \textbf{3.89} & 1.7\%  \\ 
ARDrive (8k entries)    & 32.1 & 8.0  & 0.63 & 4.06 & 36.5\% \\ 
ARDrive (13k entries)   & \textbf{39.0} & 9.7  & \textbf{0.62} & 4.18 & 65.8\% \\ 
\rowcolor{pink!20}
\textbf{ARDrive (16k entries)} 
                         & 38.9 & \textbf{10.1} & \textbf{0.62} & 4.14 & 66.0\% \\ 
\hline \toprule
\end{tabular}}
\label{tab:ablation_training_entries_bddx}
\end{table}

Moreover, BDD-X~\citep{BDDX} is a 3-turn multi-turn dataset with action, justification, and signal prediction turns. Meanwhile, our paper reports RAG usage at the dialog level, not the turn level. To avoid redundancy and additional latency, once retrieval has been triggered for a sample, later turns do not re-inject the same knowledge. For reporting the RAG usage rate, a dialog is counted as RAG-used if retrieval is triggered at least once. Otherwise it is counted as No-RAG. This means that a dialog is already counted as “RAG-used” once retrieval is triggered at least once, even if the other turns still behave like No-RAG. Therefore, to further understand how KB size affects performance on BDD-X~\citep{BDDX}, it is necessary to go beyond the dialog-level statistic and examine which turns are actually benefiting from retrieval. Under this turn-level view, the effect from 1k to 8k becomes much clearer. The gains in this range are not uniform across turns. On the justification turn, Justification B4 increases from 7.7 to 8.0 (about 3.75\% relative improvement), while the correct RAG triggering rate rises sharply from 1.5\% to 36.7\%. By contrast, on the action turn, Action B4 increases only from 31.9 to 32.1 (about 0.6\% relative improvement), and the correct RAG triggering rate also rises only marginally from 0.0\% to 5.7\%. This alignment suggests that when the KB grows from 1k to 8k, the benefit of retrieval appears first and much more clearly on the justification turn, while the action turn still receives only very limited retrieval support. Therefore, at this stage, the effect of a larger KB is mainly reflected in justification, rather than in a broad improvement across all major metrics. By contrast, from 8k to 13k, the correct RAG triggering rate rises sharply on both major high-level turns, \emph{i.e.}, from 5.7\% to 75.3\% on action, and from 36.7\% to 56.6\% on justification. This matches the corresponding metric changes, where Action B4 improves from 32.1 to 39.0 and Justification B4 improves from 8.0 to 9.7. In other words, once retrieval becomes strong enough to benefit not only justification but also action, the main performance gains become clearly visible.

Therefore, our current evidence suggests a more layered interpretation of KB size on BDD-X \citep{BDDX}. Because BDD-X \citep{BDDX} is a multi-turn benchmark, the dialog-level RAG ratio alone is insufficient to explain performance changes. As the KB grows, retrieval benefit becomes visible earlier on justification in our analysis, while the main overall gains emerge only when retrieval quality becomes sufficiently strong to also substantially improve action-turn triggering.

\subsection{Qualitative Results}

\begin{figure}[!htb]
  \centering
  \includegraphics[width=1.0\linewidth]{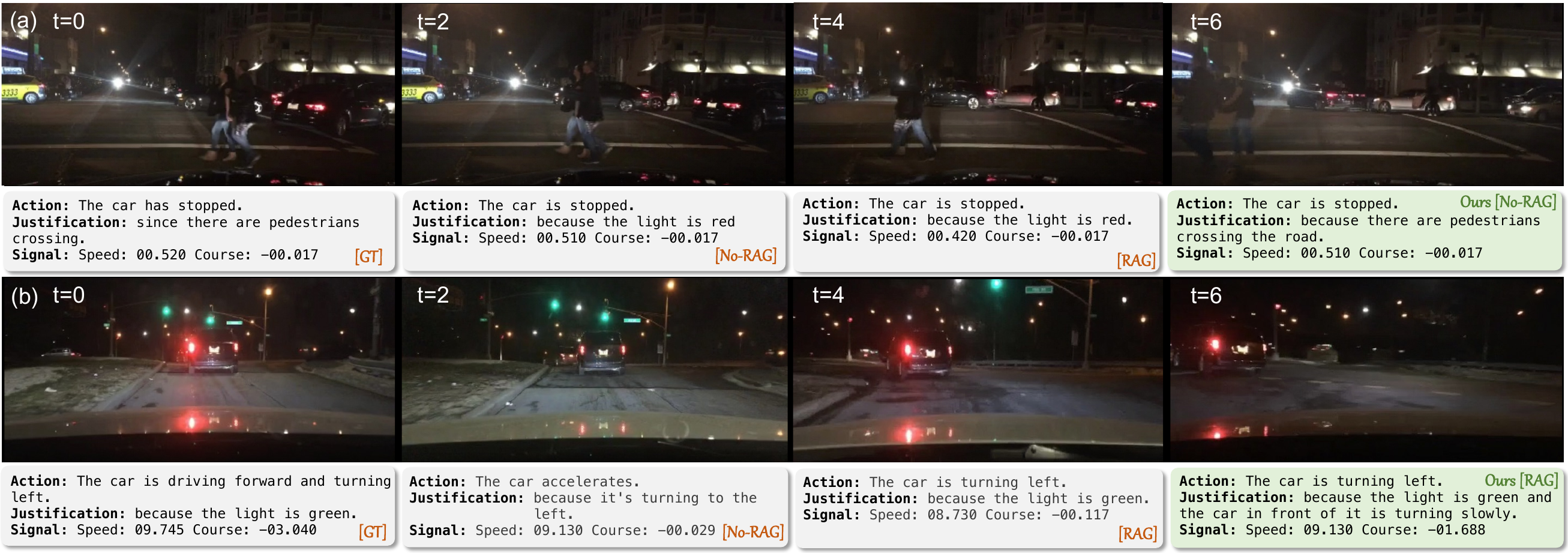}
   \caption{
    Visualization of the video, corresponding ground truth (\textcolor{orange}{[GT]}), and representative results produced by Base (No-RAG) (\textcolor{orange}{[No-RAG]}), Base (RAG) (\textcolor{orange}{[RAG]}), and our \textcolor{YellowGreen}{\textbf{ARDrive}} in the BDD-X dataset \citep{BDDX}. Please refer to the zoomed-in view for better visualization.
    }
   \label{fig:vis_results}
\end{figure}

Fig.~\ref{fig:vis_results} presents examples that illustrate the adaptive RAG behavior of ARDrive. When the current observation already provides sufficient visual cues, ARDrive learns to suppress RAG and reason directly in the No-RAG mode (Fig.~\ref{fig:vis_results}(a)). In contrast, when the scene involves greater contextual uncertainty, ARDrive selectively activates the RAG mode to enhance reasoning (Fig.~\ref{fig:vis_results}(b)). These qualitative results demonstrate that ARDrive achieves a more favorable balance between accuracy and efficiency.

Notably, in Fig.~\ref{fig:vis_results}(a), the justification predicted by ARDrive outperforms both the No-RAG and Always-RAG baselines, and in Fig.~\ref{fig:vis_results}(b), ARDrive produces more accurate signal and justification outputs than either baseline. We attribute this to the adaptive RAG training process, which encourages the model to more deeply understand the current observation \citep{RetrievalQA} in order to decide whether RAG is necessary. As a result, the model develops stronger intrinsic reasoning capability, allowing it to outperform both static strategies in some cases.

\begin{figure}[!htb]
  \centering
  \includegraphics[width=1.0\linewidth]{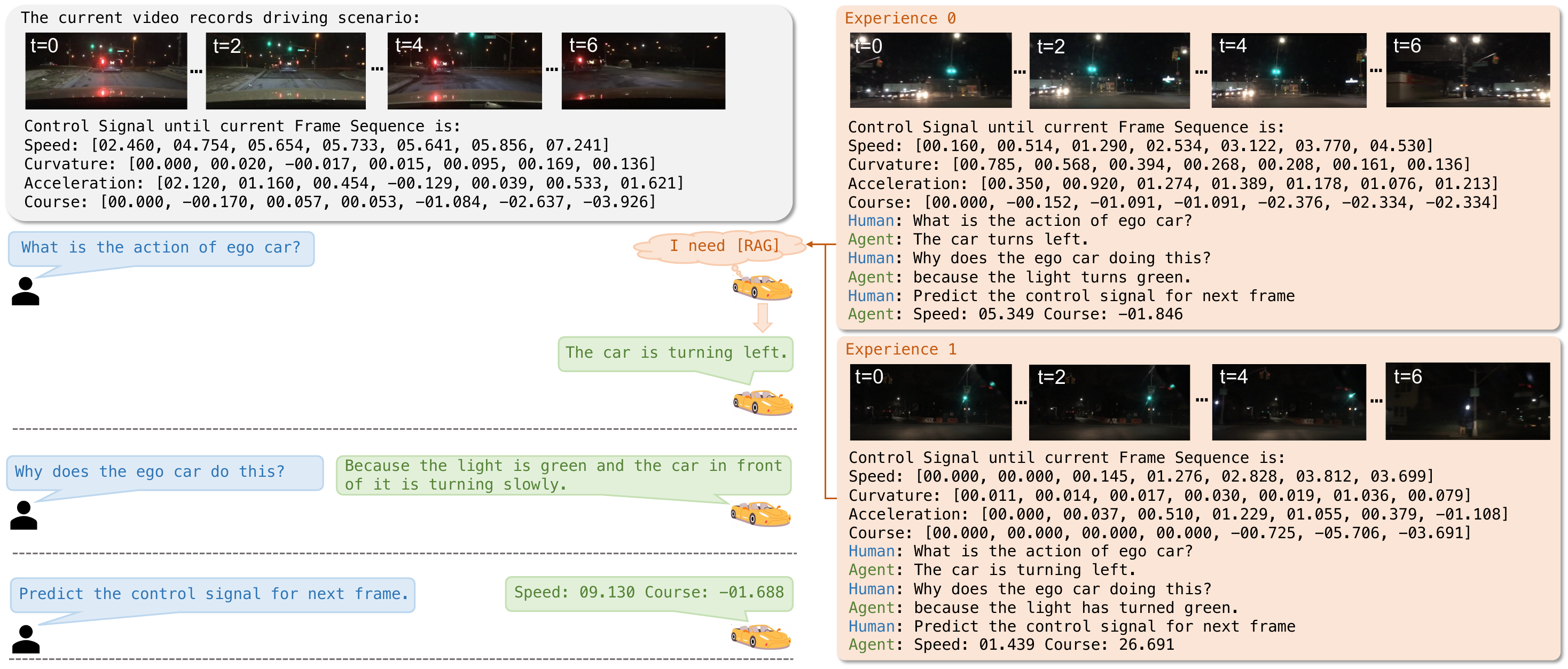}
   \caption{
   Detailed visualization of the case in Fig.~\ref{fig:vis_results} where ARDrive decides to use RAG}
   \label{fig:rag_vis} 
\end{figure}

\begin{figure}[!htb]
  \centering
  \includegraphics[width=0.7\linewidth]{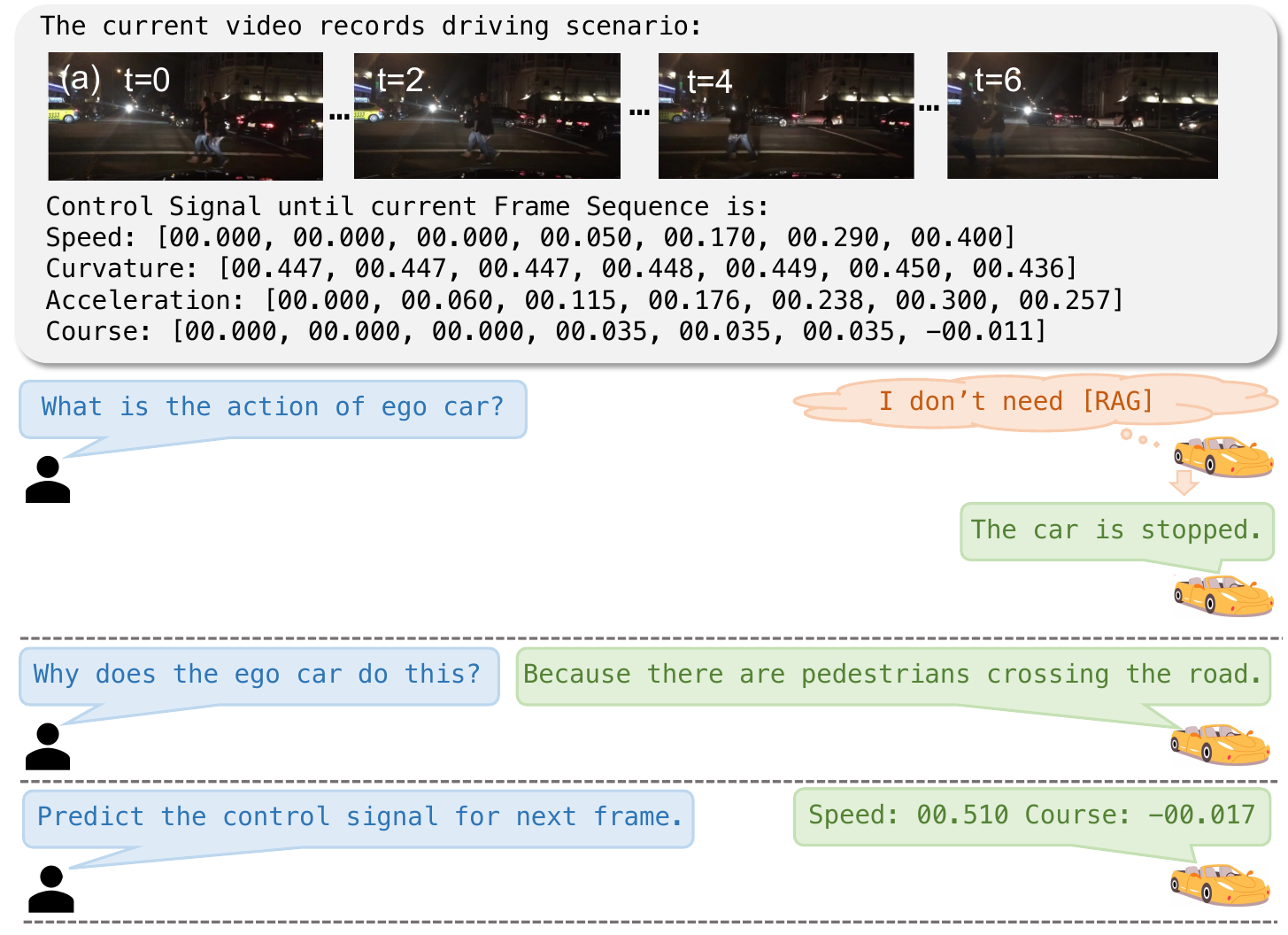}
   \caption{
    Detailed visualization of the case in Fig.~\ref{fig:vis_results} where ARDrive decides not to use RAG}

   \label{fig:no_rag_vis} 
\end{figure}

We provide expanded visualizations in Fig. \ref{fig:rag_vis} and Fig. \ref{fig:no_rag_vis} for the cases in Fig. \ref{fig:vis_results}. Notably, in Fig. \ref{fig:vis_results}, the two retrieved experiences both describe left turns under a green signal, which guides ARDrive to correctly answer the green light. Moreover, ARDrive does not merely repeat the retrieved content but also analyzes the current observation to identify a lead vehicle initiating a left turn. This shows that in certain cases ARDrive can integrate retrieved context with the present scene to produce a more informative and accurate output.

\subsection{Discussion}
\label{sec:discussion}

\subsubsection{Originality of Our ARDrive}
 
Prior adaptive-RAG studies establish adaptive retrieval as a general concept, while also showing that its effective formulation for a specific task can constitute a meaningful contribution. Following this view, ARDrive develops an autonomous-driving-specific adaptive RAG process. ARDrive shows empirically that this problem matters in this domain and establishes adaptive retrieval as a meaningful and learnable problem in autonomous driving.

ARDrive challenges the assumption that retrieval is always beneficial for AD. Prior AD-RAG methods such as RAG-Driver and SafeAuto are built on the implicit assumption that retrieval is uniformly beneficial and therefore apply retrieval in an always-on manner. ARDrive shows that Always-RAG is not optimal in AD, \emph{i.e.}, retrieval should be used selectively, and learning when to retrieve improves both efficiency and performance. We believe this is a meaningful domain-grounded contribution.

ARDrive makes RAG necessity learnable in autonomous driving, where such supervision is not directly available. The key challenge in autonomous driving is that whether retrieval is beneficial is determined by the actual reasoning gain that RAG provides under the current context. As a result, the retrieval-needed supervision is not directly available. Therefore, ARDrive formulates retrieval necessity as a comparative utility problem between RAG and No-RAG, and learns this decision through a performance-driven learning pipeline tailored to AD. In particular, we design an automatic labeling strategy based on RAG-vs.-No-RAG comparison, and further use a scorer to provide supervision for training the policy.

\subsubsection{Reliability of the LLM Scorer}

The reliability of the LLM Scorer used in ARDrive is supported by validations at multiple stages.

(1) \emph{We have conducted additional human evaluation to validate the final explanations and RAG decisions.} Specifically, we conducted a blinded evaluation on the full BDD-X test set (N=2,123) with five annotators. Each sample was independently evaluated by five annotators, and all reported labels were determined by majority vote. For retrieval helpfulness, annotators compared the RAG and No-RAG outputs under the same input and judged whether retrieval improved the final response. Gate agreement measures whether ARDrive’s RAG/No-RAG decision matches this majority judgment after excluding neutral cases. ARDrive achieved 83.6\% factual correctness and 82.9\% safety relevance. Among activated retrievals, 57.4\% were judged helpful, 29.1\% neutral, and 13.5\% harmful. The gate agreed with the majority human judgment in 64.2\% of non-neutral cases. Besides, among samples where human annotators judge retrieval to be harmful, ARDrive selects No-RAG in approximately 54.1\% of cases, compared with an overall No-RAG rate of 34.0\%. This higher avoidance rate indicates that the learned gate preferentially suppresses potentially harmful retrieval rather than uniformly skipping retrieval across samples.

(2) \emph{We have validated the scorer-generated supervision.} Five annotators audited a random 10\% of the 32,780 Action and Justification pseudo-labels generated from the BDD-X training set (N=3,278). The automatic labels agreed with the majority human judgment in 99\% of Action samples and 92\% of Justification samples (Sec. \ref{sec:SFT}).

(3) \emph{Table \ref{tab:ablation_LLM_scorer} ablates the scorer in both training stages.} Replacing the LLM scorer with traditional metrics reduces the B4 scores of Action and Justification. Thus, the scorer provides a more effective training signal.

(4) \emph{Table \ref{tab:ablation_llm} evaluates 1,000 test samples using Qwen-Max~\citep{qwen}, Claude Sonnet 4~\citep{claude4}, DeepSeek-R1~\citep{deepseekai2025deepseekr1incentivizingreasoningcapability}, Gemini 2.5 Pro~\citep{gemini}, and GPT-5~\citep{openai2025gpt5}.} All five scorers consistently rank ARDrive above No-RAG. 

(5) \emph{The main results themselves are evaluated using conventional metrics, including BLEU-4, METEOR, and CIDEr.} Our main evaluation uses conventional language metrics. The improvements on conventional metrics validate the effectiveness of the LLM scorer.

Collectively, the human assessment, human pseudo-label audit, metric-based ablation, cross-scorer evaluation, and independent task metrics provide evidence that the reported improvements are not specific to a single LLM evaluator.

\subsubsection{System Bottleneck of the Latency}

The main system bottleneck is the VLM reasoning cost of processing the additional retrieved context. Specifically, we performed an online retrieval benchmark on the same device used in our paper and found that the retrieval stage (query embedding and nearest-neighbor search) is about 1 ms/query on average. This indicates that the dominant overhead comes from the model-side computation needed to consume the extra retrieved context, which explains why the latency reduction is smaller than the reduction in RAG frequency (Table \ref{tab:comparison_efficiency}). ARDrive provides a way to reduce unnecessary RAG-induced overhead. Other methods such as backbone optimization, context compression, and quantization are complementary and can be combined with ARDrive.

\subsubsection{Comparison with Adaptive Retrieval Baselines}

To examine whether the gains of ARDrive can be reproduced by simpler adaptive retrieval strategies, we compare it with three baselines covering retrieval similarity, generation uncertainty, and learned multimodal routing.

\begin{table}[!htb]
\centering
\caption{Comparison with adaptive retrieval baselines on the BDD-X dataset~\citep{BDDX}. We report BLEU-4 for action and justification prediction, RMSE for speed and course prediction, and the dialogue-level RAG ratio.}
\setlength{\abovecaptionskip}{0cm}
\setlength{\tabcolsep}{1.0mm}
\renewcommand\arraystretch{1.1}
\resizebox{0.98\linewidth}{!}{
\begin{tabular}{c|c|c|c|c|c}
\hline \toprule
\textbf{Method}
& \textbf{Action B4} $\uparrow$
& \textbf{Justification B4} $\uparrow$
& \textbf{Speed RMSE} $\downarrow$
& \textbf{Course RMSE} $\downarrow$
& \textbf{RAG Ratio} $\downarrow$ \\
\midrule
Base (No-RAG)
& 31.7 & 7.4 & 0.63 & 3.94 & 0.0\% \\

Retrieval-similarity threshold
& 35.0 & 9.2 & 0.66 & 3.96 & 52.7\% \\

Entropy threshold
& 36.3 & 7.5 & 0.64 & 4.14 & 45.9\% \\

Multimodal learned classifier
& 37.7 & 8.4 & 0.63 & 4.64 & 100.0\% \\

Base (Always-RAG)
& 38.1 & 9.3 & 0.65 & \textbf{3.85} & 100.0\% \\

\rowcolor{pink!20}
\textbf{ARDrive}
& \textbf{38.9}
& \textbf{10.1}
& \textbf{0.62}
& 4.14
& 66.0\% \\
\hline \toprule
\end{tabular}}
\label{tab:adaptive_rag_baselines}
\end{table}

For all methods, the dialogue-level RAG ratio counts a dialogue as using RAG if retrieval is activated in any of its three task turns.

(1) \emph{Both threshold-based baselines perform worse than ARDrive.} The retrieval-similarity baseline activates RAG when the top-1 cosine similarity returned by the retrieval encoder exceeds the mean similarity computed on the training set. The entropy baseline first generates a short No-RAG draft and activates RAG when its mean token entropy exceeds the corresponding training-set mean. Both thresholds remain fixed during testing, and the latency of the entropy baseline includes the preliminary draft generation. These results show that retrieval similarity or generation uncertainty alone cannot reliably estimate the actual utility of retrieval in multimodal driving.

(2) \emph{Under the dialogue-level metric, the classifier fails to provide an effective trade-off.} Its three task-specific classifiers activate RAG for 74.9\% of Action samples, 46.5\% of Justification samples, and 36.5\% of Signal samples. Following our dialog-level evaluation protocol described in Appendix B.2, a sample is counted as using RAG if retrieval is triggered in any of its three turns. Under this protocol, every test sample is assigned RAG by at least one classifier head, resulting in a 100\% dialogue-level RAG ratio. Therefore, the classifier provides no dialogue-level retrieval saving and performs worse than ARDrive on all four metrics. It also underperforms Always-RAG on Action, Justification, and Course.

\subsubsection{When does ARDrive choose to use RAG?}
To better understand the behavior of the learned adaptive RAG strategy, we further analyze the textual summaries produced by ARDrive on the BDD-X test set \citep{BDDX}. For each sample, we examine the model’s final decision description and manually categorize the underlying driving situation. Among the samples where ARDrive selects the No-RAG mode, we find that roughly 45\% correspond to simple stopped scenarios (for example, “The car is stopped”) and about 30\% to straightforward cruising (“The car is driving forward” with no notable interactions). In contrast, the samples where ARDrive chooses the RAG mode are dominated by more complex situations, such as “The car is merging into the lane to its right”, “The car accelerates and turns right”, or “The car is moving slowly forward in traffic.” This distribution suggests that the learned RAG gate is not triggering randomly or uniformly, but has aligned with scenario complexity, \emph{i.e.}, ARDrive tends to skip RAG in low-uncertainty steady states, while reserving RAG for decision-critical transitions and semantically ambiguous situations where additional contextual reasoning is beneficial.

Moreover, We constructed a safety-critical subset from the BDD-X~\citep{BDDX} test set to capture scenarios involving pedestrian interaction, turning/intersection maneuvers, braking/stopping, and lane-change/merge behaviors, since these cases are generally more safety-sensitive than simple cruising. This subset covers 49\% of the BDD-X test set. We found that the overall RAG activation rate is 66\%, while the activation rate on this safety-critical subset is 69\%, compared with 63\% on the remaining samples. This suggests that the learned policy tends to activate retrieval more often in safety-critical scenarios, and ARDrive correspondingly activates RAG more frequently in these cases. Importantly, this is an empirical behavior of the learned policy, not because ARDrive is explicitly triggered by safety labels, but because its activation strategy is learned based on whether retrieval improves the current reasoning

Besides, ARDrive remains effective on this safety-critical subset and activates RAG more frequently for them. On the safety-critical subset defined above, the RAG activation rate is 69\%, compared with 63\% on the remaining test samples. As shown in Table~\ref{tab:safety_critical_bddx}, ARDrive achieves the best Action, Justification, and Speed performance on this subset, supporting the effectiveness of its learned retrieval policy in safety-sensitive scenarios. Nonetheless, ARDrive increases Course RMSE. This task-dependent trade-off suggests using ARDrive for Action, Justification, and Speed prediction while retaining No-RAG for Course prediction, which achieves the lowest error on this subset. Since BDD-X follows an open-loop evaluation protocol, this trade-off does not directly imply degraded closed-loop driving performance. Constrained MPC and a verified fallback controller can further safeguard against potentially unsafe steering predictions.

\begin{table}[!htb]
\centering
\caption{Performance comparison on the safety-critical subset of the BDD-X test set~\citep{BDDX}. We report BLEU-4 for action and justification prediction and RMSE for speed and course prediction.}
\setlength{\abovecaptionskip}{0cm}
\setlength{\tabcolsep}{1.0mm}
\renewcommand\arraystretch{1.1}
\resizebox{0.75\linewidth}{!}{
\begin{tabular}{c|c|c|c|c}
\hline \toprule
\textbf{Method}
& \textbf{Action B4} $\uparrow$
& \textbf{Justification B4} $\uparrow$
& \textbf{Speed RMSE} $\downarrow$
& \textbf{Course RMSE} $\downarrow$ \\
\midrule
Base (No-RAG)
& 34.4
& 10.0
& 0.56
& \textbf{2.26} \\

Base (Always-RAG)
& 39.2
& 9.2
& 0.57
& 2.44 \\

\rowcolor{pink!20}
\textbf{ARDrive}
& \textbf{42.9}
& \textbf{10.7}
& \textbf{0.53}
& 3.19 \\
\hline \toprule
\end{tabular}}
\label{tab:safety_critical_bddx}
\end{table}

\subsubsection{Detailed Discussion of the Course prediction}
We observe that course prediction seems to benefit less from our adaptive RAG strategy, as shown in Tables~\ref{tab:comparison_RAG_no_RAG_performance}, \ref{tab:comparison_with_others}, and \ref{tab:ablation_training}. Course prediction consistently improves with RAG, while speed prediction performs better without it. This discrepancy arises from the BDD-X dataset~\citep{BDDX}, where speed and course are generated in the same reasoning round but exhibit different sensitivities to retrieval. Their conflicting RAG preferences introduce noisy gradients during joint optimization, slightly degrading course accuracy~\citep{GRPO}.

Moreover, the under-activation of retrieval in course-sensitive cases causes the degradation in Table \ref{tab:comparison_RAG_no_RAG_performance}. Course prediction is more retrieval-sensitive than speed prediction. Our further case analysis shows that the cases where speed improves but course degrades are associated with lower RAG usage and simpler scenarios. Their RAG activation rate is 6\% lower, and turning scenarios are 10\% less frequent than in the opposite cases (where speed degrades but course improves). This suggests that course degradation mainly occurs when ARDrive suppresses RAG in cases that appear simple. In such cases, the model behaves more like No-RAG, which tends to help speed but hurt course. Conversely, in more complex cases, retrieval is triggered more often and is more favorable to course. 

To verify that this limitation is due to dataset design rather than model capacity, we evaluate ARDrive on the motion prediction task of the processed DriveLM dataset~\citep{DriveLM, safeauto} (Table~\ref{tab:comparison_drivelm}). ARDrive significantly outperforms prior methods, demonstrating its effectiveness for low-level reasoning.

\subsubsection{Closed-Loop Driving Evaluation}

In Table~\ref{tab:closed_loop_bench2drive}, we further evaluate ARDrive on Bench2Drive~\citep{Bench2Drive} (220 routes), a CARLA-based benchmark for closed-loop autonomous driving. Compared with open-loop evaluation on fixed observations, closed-loop driving continuously feeds previous decisions back into the environment and is therefore more sensitive to accumulated prediction errors and policy instability. This experiment evaluates whether ARDrive's adaptive retrieval policy can transfer from open-loop training to sequential closed-loop driving, where retrieval decisions directly affect subsequent vehicle behavior and observations.

\begin{table}[!htb]
\centering
\caption{Closed-loop driving performance of ARDrive and RAG baselines on  Bench2Drive~\citep{Bench2Drive}. We report Driving Score (DS), Route Completion (RC), Infraction Penalty (IP), Success Rate (SR), and the decision-step RAG ratio.}
\setlength{\abovecaptionskip}{0cm}
\setlength{\tabcolsep}{1.0mm}
\renewcommand\arraystretch{1.1}
\resizebox{0.95\linewidth}{!}{
\begin{tabular}{c|c|c|c|c|c}
\hline \toprule
\textbf{Method} 
& \textbf{Driving Score} $\uparrow$ 
& \textbf{Route Completion} $\uparrow$ 
& \textbf{Infraction Penalty} $\uparrow$ 
& \textbf{Success Rate} $\uparrow$ 
& \textbf{Decision-step RAG Ratio} \\ 
\midrule
Base (No-RAG) 
& 31.015 
& 43.704\% 
& 0.769 
& 3.182\% 
& 0.0\% \\

Base (Always-RAG) 
& 27.191 
& 36.286\% 
& 0.797 
& 3.636\% 
& 100.0\% \\

\rowcolor{pink!20}
\textbf{ARDrive} 
& \textbf{35.795} 
& \textbf{44.108\%} 
& \textbf{0.841} 
& \textbf{5.455\%} 
& \textbf{3.806\%} \\

\hline \toprule
\end{tabular}}
\label{tab:closed_loop_bench2drive}
\end{table}

(1) \emph{We retrain ARDrive on the open-loop Bench2Drive~\citep{Bench2Drive} training data and evaluate its open-loop-to-closed-loop transfer without any simulator rollouts or closed-loop policy optimization.} Specifically, we rebuild the retrieval engine using the Bench2Drive~\citep{Bench2Drive} training set, reconstruct the RAG/No-RAG supervision labels, and repeat the complete ARDrive training pipeline from SFT to GRPO. No closed-loop trajectories, simulator rollouts, or policy-level rewards are used during training. During closed-loop evaluation, the model receives the current visual observation and ego state and predicts the target Speed and Course at each decision step. A fixed low-level controller, shared by No-RAG, Always-RAG, and ARDrive, converts these predictions into CARLA control commands. The longitudinal controller maps the error between the predicted and current speed to throttle or brake, while the lateral controller converts the predicted course into steering. The resulting throttle, brake, and steering commands are then executed in CARLA. Therefore, the only difference among the three settings is their retrieval policy.

(2) \emph{ARDrive’s closed-loop results are within the expected range.} Without using closed-loop trajectories or policy optimization, ARDrive achieves a Driving Score of 35.795 and a strict Success Rate of 5.455\%. As contextual references, open-loop-trained AD-MLP and TCP-ctrl report Driving Scores of 18.05 and 30.47 and Success Rates of 0\% and 7.27\%, respectively, under the official Bench2Drive~\citep{Bench2Drive} setting. They provide useful context showing that ARDrive’s scores fall within a reasonable and non-trivial range for open-loop-trained models evaluated in closed loop.

(3) \emph{The comparison among retrieval strategies shows that ARDrive learns an effective retrieval policy for closed-loop driving.} On the complete 220-route Bench2Drive~\citep{Bench2Drive} evaluation, Always-RAG achieves a slightly higher Infraction Penalty and Success Rate than No-RAG, but substantially reduces Route Completion and the overall Driving Score, indicating that continuously injecting retrieved context can interfere with sustained driving control. ARDrive avoids this trade-off by activating RAG on only 3.806\% of decision steps, while achieving the best Driving Score, Route Completion, Infraction Penalty, and Success Rate among all three strategies. These results demonstrate that ARDrive selectively invokes retrieval when it is beneficial to closed-loop decision making.

\begin{table}[!htb]
\centering
\caption{Comparison between ARDrive and Random-Gate under a matched retrieval budget on Bench2Drive~\citep{Bench2Drive}.}
\setlength{\abovecaptionskip}{0cm}
\setlength{\tabcolsep}{1.0mm}
\renewcommand\arraystretch{1.1}
\resizebox{0.95\linewidth}{!}{
\begin{tabular}{c|c|c|c|c|c}
\hline \toprule
\textbf{Method}
& \textbf{Driving Score} $\uparrow$
& \textbf{Route Completion} $\uparrow$
& \textbf{Infraction Penalty} $\uparrow$
& \textbf{Success Rate} $\uparrow$
& \textbf{Decision-step RAG Ratio} \\
\midrule
Random-Gate
& 30.302
& 43.520\%
& 0.754
& 5.455\%
& 3.806\% \\

\rowcolor{pink!20}
\textbf{ARDrive}
& \textbf{35.795}
& \textbf{44.108\%}
& \textbf{0.841}
& \textbf{5.455\%}
& \textbf{3.806\%} \\
\hline \toprule
\end{tabular}}
\label{tab:closed_loop_random_gate}

\end{table}

(4) \emph{Effectiveness of learned retrieval decisions in closed-loop driving.}
To isolate the contribution of learned retrieval decisions, we compare ARDrive with Random-Gate under a matched decision-step RAG ratio of 3.806\%. Random-Gate replaces only the learned gate with random retrieval assignments, keeping the generator, retrieval engine, and low-level controller fixed. As shown in Table~\ref{tab:closed_loop_random_gate}, ARDrive achieves higher Driving Score, Route Completion, and Infraction Penalty, with the same Success Rate and retrieval budget. These results demonstrate that the closed-loop gains stem from more effective retrieval allocation.

\subsection{The temporal consistency of the ARDrive}
We observed that the [RAG] gate is relatively stable in continuous video streams. Specifically, we evaluated 100 real driving videos using a 3-second sliding window. Across all adjacent-window pairs, the proportion of unreasonable [RAG] gate switches is about 2.0\%. Separately, the proportion of pairs in which a change in retrieved content leads to a change in model output is about 1.8\%. These results suggest that both the retrieval gate and the resulting model behavior are relatively stable in continuous video streams. However, we do not exclude the possibility of temporal fluctuation in real-world deployment, since this is a broader challenge in sequential autonomous driving systems rather than an issue unique to ARDrive. Our paper mainly focuses on adaptive retrieval learning. The issue raised here is therefore an important extension setting beyond the main research focus of the paper. In practice, this can be handled with strategies such as temporal smoothing, hysteresis with separate on/off thresholds, or minimum hold time before switching. These refinements are orthogonal to the core ARDrive framework and can be naturally added in real deployment.

\subsubsection{Limitations and Future Works}
Our contribution is a general training framework for learning a domain-matched retrieval policy for autonomous driving. We apply the same pseudo-labeling, SFT, and RL pipeline separately to BDD-X~\cite{BDDX} and DriveLM~\cite{DriveLM}, allowing each model to learn when retrieval is useful under its own data distribution and task definition. ARDrive consistently outperforms No-RAG and Always-RAG. 

However, the trained gate is specific to the target dataset and retrieval engine. Once training is completed, changing the retrieval engine at test time does not update the frozen gate, because the retrieval decision is made before the retrieved content is observed. Therefore, ARDrive does not aim to learn a single universal retrieval policy that transfers across domains without adaptation.  Extending a trained gate to unseen domains without retraining remains an important direction for future work.

\end{document}